\documentclass[10pt,twocolumn,letterpaper]{article}
\PassOptionsToPackage{table}{xcolor}

\usepackage[pagenumbers]{cvpr}
\usepackage{times,graphicx,amsmath,amssymb,booktabs,multirow,array,xspace}
\usepackage[table]{xcolor}
\usepackage{microtype}
\definecolor{cvprblue}{HTML}{286090}
\definecolor{costateal}{HTML}{087F8C}
\definecolor{takebg}{HTML}{EFF6F5}
\definecolor{authororange}{HTML}{9C5315}
\usepackage[skins]{tcolorbox}
\usepackage{needspace}
\newtcolorbox{questionbox}{
  enhanced,
  colback=white,colframe=costateal,
  boxrule=0.5pt,arc=1.3pt,
  left=4pt,right=4pt,top=3pt,bottom=3pt,boxsep=0pt,
  before skip=5pt,after skip=5pt,
  fontupper=\small
}
\newtcolorbox{keytakeaway}{
  enhanced,
  colback=takebg,frame hidden,
  borderline west={1.2pt}{0pt}{costateal},
  sharp corners,
  left=5pt,right=4pt,top=3pt,bottom=3pt,boxsep=0pt,
  before skip=5pt,after skip=5pt,
  fontupper=\small
}

\usepackage[pagebackref,breaklinks,colorlinks,allcolors=cvprblue]{hyperref}
\def\confName{CVPR}
\def\confYear{2027}
\newcommand{\method}{CoSTA\xspace}

\newcommand{\D}{\mathcal{D}}
\newcommand{\T}{\mathcal{T}}
\newcommand{\Sset}{\mathcal{S}}
\newcommand{\Fset}{\mathcal{F}}
\newcommand{\Pset}{\mathcal{P}}
\newcommand{\Mset}{\mathcal{M}}

\usepackage{booktabs}
\usepackage{xcolor}
\usepackage{tabularx}
\usepackage{enumitem}
\usepackage{placeins}
\usepackage{xurl}
\newcolumntype{Y}{>{\raggedright\arraybackslash}X}
\definecolor{gapnegative}{HTML}{B23A48}
\definecolor{gappositive}{HTML}{1c7c54}

\newcommand{\srpos}[2]{%
  \shortstack{#1\\[-1pt]
  {\scriptsize\textcolor{gappositive}{(#2)}}}}
\newcommand{\srneg}[2]{%
  \shortstack{#1\\[-1pt]
  {\scriptsize\textcolor{gapnegative}{(#2)}}}}

\renewcommand{\srpos}[2]{%
  \mbox{#1\,{\scriptsize\textcolor{gappositive}{(#2)}}}}
\renewcommand{\srneg}[2]{%
  \mbox{#1\,{\scriptsize\textcolor{gapnegative}{(#2)}}}}

  \DeclareRobustCommand{\trainicon}{%
  \raisebox{-0.2ex}{\includegraphics[height=1.8ex]{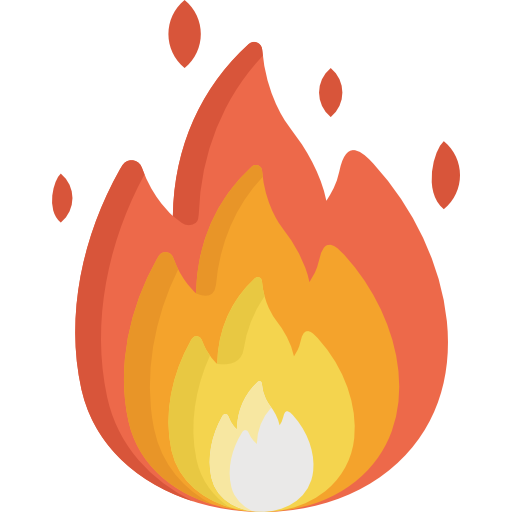}}}
\DeclareRobustCommand{\freezeicon}{%
  \raisebox{-0.2ex}{\includegraphics[height=1.8ex]{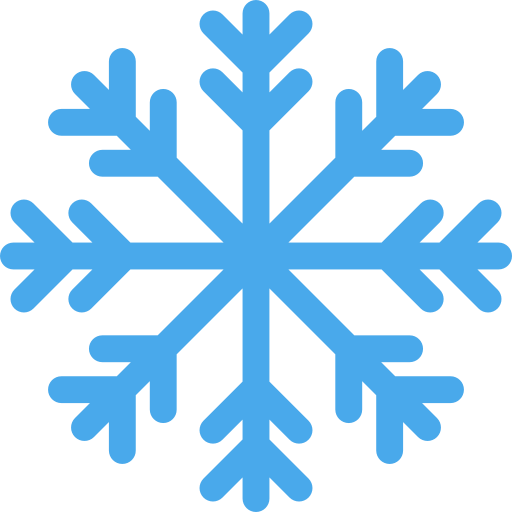}}}

\title{Compositional Scene-Task Transfer for Multi-Task Multi-Scene Robot Learning}
\author{%
Zheda Mai$^{1}$ \quad
Ke Zhang$^{2}$ \quad
Yifan Li$^{3}$ \quad
Qianzhong Chen$^{4}$ \quad
Xiao Zeng$^{2}$\\[2pt]
Muyuan Lin$^{2}$ \quad
Lu Xia$^{2}$ \quad
Min Sun$^{2}$ \quad
Wei-Lun Chao$^{5}$ \quad
Cheng-Hao Kuo$^{2}$\\[6pt]
{\normalsize
$^{1}$The Ohio State University \quad
$^{2}$Amazon \quad
$^{3}$Michigan State University}\\[2pt]
{\normalsize
$^{4}$Stanford University \quad
$^{5}$Boston University}
}

\usepackage{array}
\usepackage{booktabs}
\usepackage{multirow}
\usepackage{cuted}    
\usepackage{caption}  
\makeatletter
\newcommand{\dashcline}[1]{\@dashcline#1\@nil}
\def\@dashcline#1-#2\@nil{%
  \omit
  \@multicnt#1%
  \advance\@multispan\m@ne
  \ifnum\@multicnt=\@ne\@firstofone{&\omit}\fi
  \@multicnt#2%
  \advance\@multicnt-#1%
  \advance\@multispan\@ne
  \leaders\hbox{\rule{2pt}{\arrayrulewidth}\kern2pt}\hfill
  \cr
  \noalign{\vskip-\arrayrulewidth}}
\makeatother
\definecolor{appdraftcolor}{HTML}{9B4B00}
\definecolor{appnotecolor}{HTML}{9F263B}

\begin{document}
\maketitle



\begin{abstract}

General-purpose robots must perform diverse tasks across scenes, yet collecting demonstrations for every scene-task pair is costly and hard to scale. We investigate whether and how vision-language-action (VLA) models can transfer knowledge across scenes and tasks to handle undemonstrated combinations. We establish two compositional transfer paradigms in a multi-task, multi-scene (MTMS) setting: generalization to unseen combinations of familiar scenes and tasks, and adaptation to new scenes with demonstrations for only some tasks. Comparing parameter-sharing strategies for VLA fine-tuning motivates separating task-specific and scene-specific knowledge. We therefore propose CoSTA, \underline{Co}mpositional \underline{S}cene--\underline{T}ask \underline{A}daptation, which learns task-specific and scene-specific LoRA banks. Reusing each task LoRA across scenes and each scene LoRA across tasks encourages the learning of reusable behavioral structure and shared scene knowledge. CoSTA composes these adapters to handle undemonstrated combinations without additional training and learns new scene adapters to extend adaptation beyond demonstrated tasks. Experiments on RoboCasa365 show that CoSTA outperforms all evaluated baselines, even when demonstrations cover all scene-task pairs, suggesting its value as a general learning strategy for MTMS settings.
\end{abstract}

\section{Introduction}
\label{sec:intro}

\begin{figure*}[t]
\centering
\includegraphics[width=\textwidth]{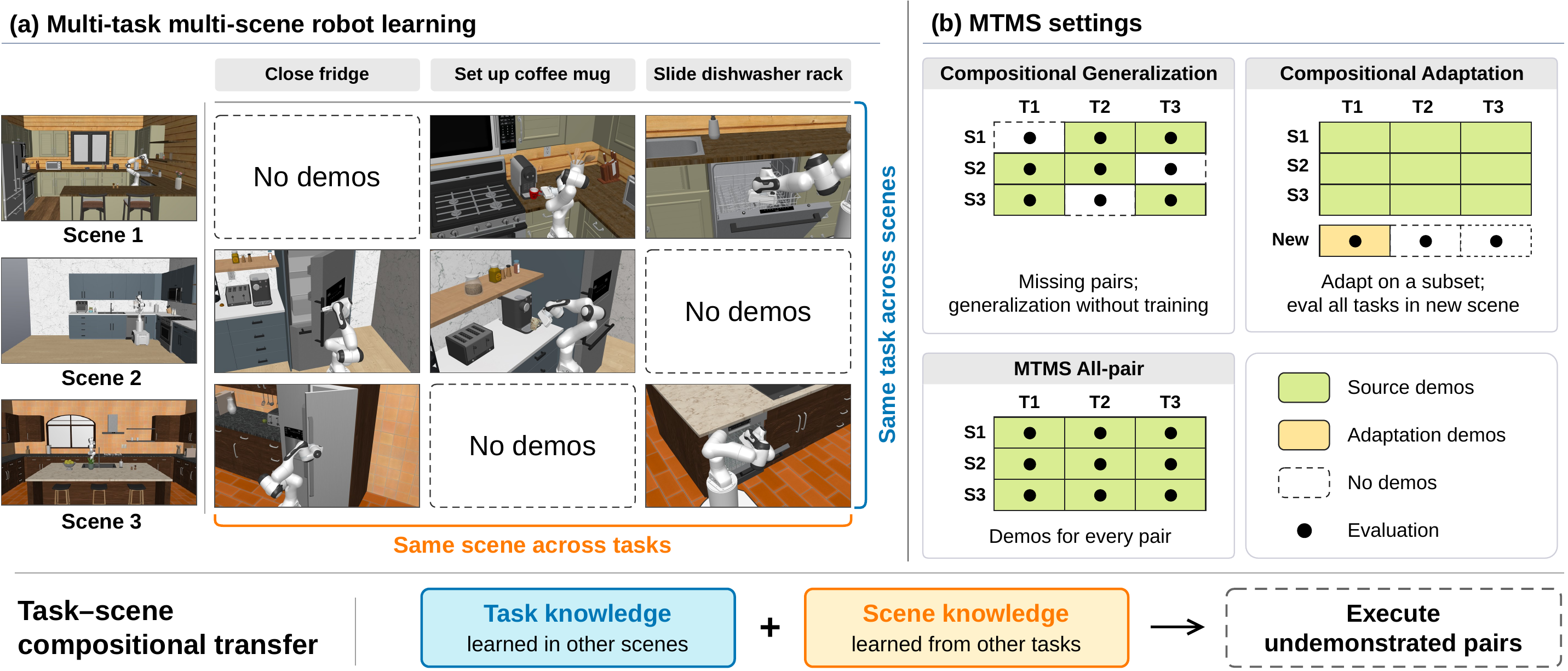}
\vspace{-6mm}
\caption{\small \textbf{Overview of multi-task multi-scene (MTMS) robot learning}. \textbf{(a)} Demonstrations organized by scene (rows) and task (columns) support complementary knowledge sharing: task knowledge across scenes and scene knowledge across tasks. \textbf{(b)} \textbf{Compositional generalization} targets undemonstrated pairs of known tasks and scenes without additional training. \textbf{Compositional adaptation} adapts the policy using demonstrations of a subset of tasks in a new scene and evaluates all tasks there. \textbf{MTMS all-pair} provides an empirical upper-bound reference for generalization. \textbf{Task–scene compositional transfer}: combining task knowledge learned in other scenes with scene knowledge gained from other tasks from the same scene to execute an undemonstrated pair.}
\label{fig:protocols}
\end{figure*}

Recent advances in vision-language-action (VLA) models have greatly accelerated progress in robot learning~\cite{brohan2023rt, pi0, groot, pi05}. With sufficient demonstrations, these models can adapt their pre-trained knowledge to execute a target task in a given scene~\cite{kim2025fine}. General-purpose robots, however, should perform diverse tasks across scenes. For example, a household robot should open drawers, operate appliances, and move objects in kitchens with different layouts and fixtures. Collecting demonstrations for every scene-task pair quickly becomes intractable as the number of tasks and scenes grows, motivating methods that transfer knowledge across scenes and tasks to handle undemonstrated combinations~\cite{synpo, bridge, gao2024efficient}.

In this paper, we systematically investigate whether and how VLA models can achieve such transfer. Inspired by prior work~\cite{mandi2022cacti, synpo, bridge, mai2024fine}, we consider a \textbf{multi-task multi-scene} (MTMS) setting and study two transfer paradigms: \textbf{compositional generalization} and \textbf{compositional adaptation} (\autoref{fig:protocols}). In compositional generalization, the VLA model is trained with demonstrations spanning all tasks and scenes, but with some scene-task pairs missing. The goal is to generalize to these undemonstrated pairs. In compositional adaptation, the learned model encounters a new scene with demonstrations for only a subset of tasks. The goal is to adapt the model using these demonstrations and evaluate its performance across the full task set. For compositional generalization, we additionally consider an optimistic data-availability regime~\cite{mandi2022cacti}, with demonstrations from all scene-task pairs, as an empirical upper-bound reference.

We then compare VLA learning strategies based on two assumptions: behavioral structure can transfer across scenes for the same task, while knowledge of a scene's visual and spatial conditions can transfer across tasks~\cite{synpo}. Combining task knowledge learned in other scenes with scene knowledge gained from other tasks may therefore enable a VLA model to execute an undemonstrated scene-task pair. Specifically, we examine how different parameter-sharing schemes support such transfer, starting all strategies from the same pre-trained VLA checkpoint.

Our baselines range from sharing all trainable parameters to organizing them by task or scene. \emph{Joint-FT} fully fine-tunes the VLA weights on all available demonstrations, while \emph{Joint-LoRA}~\cite{lora, openvla} trains a single shared LoRA with the pre-trained weights frozen. These strategies test whether a shared model can implicitly learn the structure needed for compositional transfer. Alternatively, \emph{Task-LoRA}~\cite{coral} trains one LoRA per task, shared across scenes, encouraging the learning of transferable task knowledge. We also consider the analogous \emph{Scene-LoRA}, which trains one LoRA per scene, shared across tasks, encouraging the learning of transferable scene knowledge.

Experiments on the RoboCasa365 dataset~\cite{robocasa365} reveal a striking contrast: Task-LoRA consistently emerges as the strongest baseline, while Scene-LoRA performs substantially worse. Yet both fall short of the optimistic data-availability regime on undemonstrated scene-task pairs. At first glance, Scene-LoRA's poor performance may suggest limited potential for transferring knowledge across tasks. \emph{We hypothesize, however, that its parameter-sharing strategy obscures this potential.} Opening a drawer and picking up a cup require different behaviors even in the same scene. A single scene-specific LoRA shared across tasks must therefore learn diverse task behaviors alongside shared visual and spatial information, potentially limiting its ability to capture transferable scene knowledge. \emph{This motivates combining Task-LoRA and Scene-LoRA: the former explicitly models task-specific knowledge, allowing the latter to focus on scene-specific knowledge.}


To this end, we introduce \textbf{CoSTA}, \textbf{\underline{Co}mpositional \underline{S}cene-\underline{T}ask \underline{A}daptation}, which combines task-specific and scene-specific LoRA~\cite{lora} banks on a frozen VLA backbone. Each training demonstration activates and updates only its corresponding task and scene LoRAs. Crucially, each task LoRA is trained with multiple scene LoRAs, and each scene LoRA is trained with multiple task LoRAs. \emph{Thus, each task LoRA must remain useful across scenes, and each scene LoRA must support multiple tasks.} This reuse across combinations encourages task LoRAs to capture reusable behavioral structure and scene LoRAs to capture shared visual and spatial information, providing an inductive bias toward separating task and scene knowledge.

For compositional generalization, CoSTA handles an undemonstrated scene-task pair by composing the corresponding task and scene LoRAs without additional training. Although these adapters were never trained together, they draw on complementary experience: the same task in other scenes and other tasks in the same scene. For compositional adaptation, demonstrations of a subset of tasks in a new scene train a scene LoRA that can be combined with the learned task LoRAs, potentially benefiting tasks without demonstrations. Interestingly, even in the optimistic regime with demonstrations for all scene-task pairs, CoSTA achieves noticeable gains over all baselines, suggesting its value as a general learning strategy for the MTMS setting.

Our contributions are threefold:
\begin{itemize}
\item We establish a controlled testbed based on RoboCasa365 to study compositional generalization and adaptation of VLA models in an MTMS setting.
\item We systematically investigate how different parameter-sharing strategies support learning transferable knowledge across tasks and scenes.
\item Guided by our findings, we introduce CoSTA, which learns and composes task-specific and scene-specific LoRAs, outperforming all evaluated baselines and providing a strong baseline for future MTMS research.
\end{itemize}

\section{Related Work}
\label{sec:related}

\begin{figure*}[t]
\centering
\includegraphics[width=\textwidth]{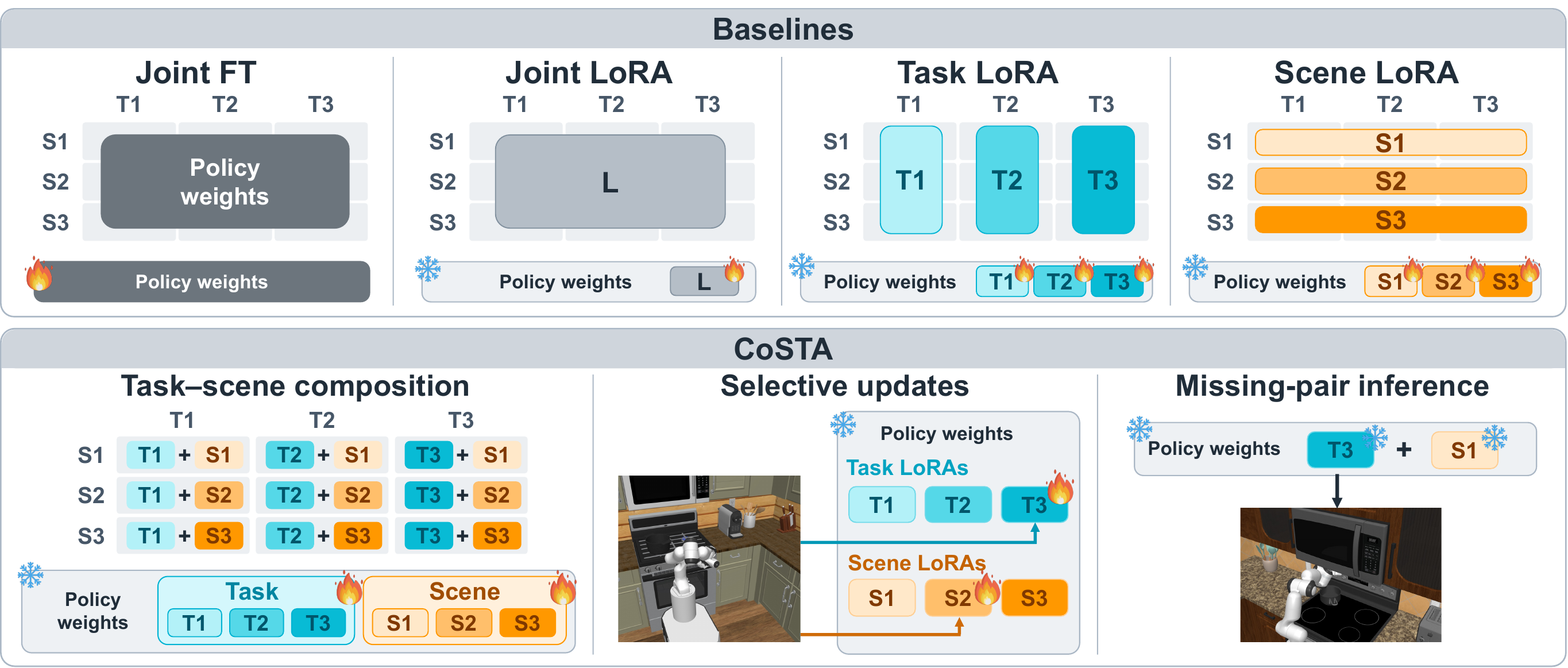}
\vspace{-6mm}
\caption{\small \textbf{Parameter sharing baselines and compositional generalization with CoSTA.}
\textbf{Top:} Joint-FT updates shared policy weights; Joint-LoRA learns one shared adapter; Task-LoRA shares each task LoRA across scenes; and Scene-LoRA shares each scene LoRA across tasks.
\textbf{Bottom:} \method composes task-specific and scene-specific LoRA updates on a frozen backbone. Each demonstration activates and updates only its corresponding LoRAs, illustrated for T3 in S2. Each task LoRA is trained with multiple scene LoRAs and vice versa, encouraging reusable task knowledge across scenes and scene knowledge across tasks. For an undemonstrated pair (T3, S1), CoSTA composes the corresponding learned LoRAs \emph{without additional training}: these LoRAs have been trained with other partners, but never together. \trainicon{} and \freezeicon{} indicate trainable and frozen
parameters, respectively.}
\label{fig:baseline}
\end{figure*}

\paragraph{Multi-task multi-scene robot learning.}
CACTI~\cite{mandi2022cacti} studies scalable visual imitation
learning across manipulation tasks and scene layouts.
RoboAgent~\cite{bharadhwaj2024roboagent} combines semantic augmentation
and action chunking to learn diverse manipulation skills
that generalize across kitchens.
Bridge Data~\cite{bridge} investigates how demonstrations
collected across tasks and domains support transfer,
including to tasks without demonstrations in a target domain.
RoboCasa365~\cite{robocasa365, nasiriany2024robocasa} provides a large-scale
household manipulation benchmark and analyzes the effects
of task and environment diversity on generalization.
Building on these efforts, we compare parameter-sharing
strategies in pretrained VLAs within a fixed task--scene
testbed, controlling demonstration coverage to study
compositional generalization and adaptation.

\paragraph{Compositional policy learning and transfer.}
Modular policies~\cite{devin2017learning} combine task-specific
and robot-specific modules to handle unseen robot--task
combinations. SynPo~\cite{synpo} composes task and environment
embeddings to generalize from sparse task--environment pairs
and adapt to new environments. BridgeData~\cite{bridge}
shows that a few tasks in a target domain
can support other tasks without target demonstrations.DART~\cite{dart} transfers domain information across tasks with weight arithmetic. CRAFT addresses undemonstrated skill
combinations in VLAs through counterfactual skill-representation alignment~\cite{yang2026same}. Other approaches learn how policy components are shared
across tasks: soft modularization routes features through
shared modules~\cite{yang2020multi}, while PaCo
constructs task policies from a shared parameter
basis~\cite{sun2022paco}.
Building on these efforts, we study compositional
generalization and adaptation in pretrained VLAs under
controlled demonstration coverage, examining how explicit
task--scene parameter sharing supports both forms of transfer.


Detailed related work is provided in appendix.

\section{Multi-Task Multi-Scene (MTMS) Learning and Compositional Transfer}
\label{sec:setup}

\begin{figure*}[t]
\centering
\includegraphics[width=\linewidth]{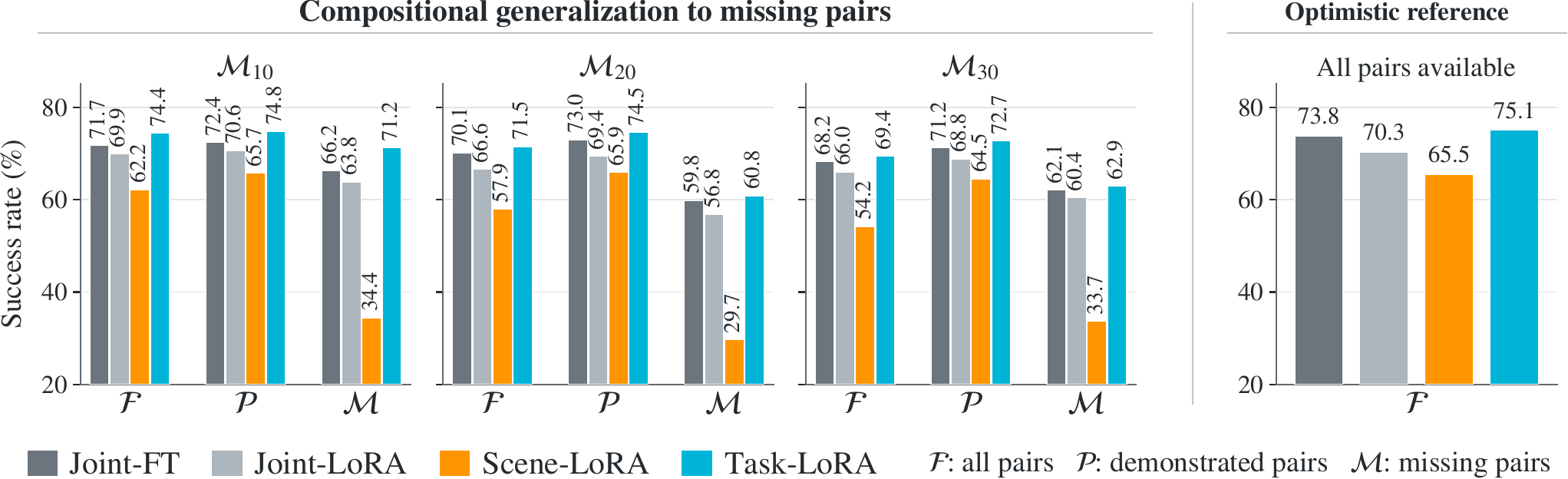}
\vspace{-6mm}
\caption{\small \textbf{Parameter-sharing baseline comparison for compositional generalization and all-pair MTMS learning.} Task-LoRA is the strongest baseline. \textbf{Left:} Success rates when demonstrations are missing for 10/20/30 task--scene pairs ($\Mset_{10}$/$\Mset_{20}$/$\Mset_{30}$). \textbf{Right:} The optimistic all-pair reference, trained and evaluated on all 90 source pairs.}

\label{fig:baselines}
\end{figure*}

We study \emph{multi-task multi-scene} (MTMS) VLA learning and {compositional scene--task transfer}: executing a task in a scene without demonstrations of that scene--task pair. We consider two paradigms: \textbf{compositional generalization} to undemonstrated combinations of source tasks and scenes, and \textbf{compositional adaptation} to a new scene using demonstrations of only a subset of tasks. Both test whether a policy can combine task knowledge acquired across scenes with scene knowledge acquired across tasks to execute undemonstrated pairs. For example, demonstrations of closing a drawer in one kitchen reveal its location and geometry. A policy could combine this scene knowledge with drawer-opening skills learned in other kitchens to open the same drawer without demonstrations of opening it there.

\subsection{Problem Formulation}

Let $\T=\{1,\ldots,N_T\}$ and $\Sset=\{1,\ldots,N_S\}$ denote the task and source-scene sets. A task specifies a manipulation goal, such as \textit{closing the refrigerator doors}; a scene specifies a kitchen's layout, fixtures, and appearance (\autoref{fig:protocols}). Their Cartesian product defines the \textbf{full pair set}, $\Fset=\T\times\Sset$.

For each pair $(t,s)$, $\D_{t,s}$ contains demonstrations
comprising visual observations $o$, robot states $q$,
a task instruction $\ell_t$, and expert action chunks $a$.
The \textbf{provided pair set} $\Pset\subseteq\Fset$ contains
the pairs whose demonstrations are available for training.
The training dataset is
\begin{equation}
    \D_{\Pset}
    =
    \bigcup_{(t,s)\in\Pset}\D_{t,s}.
    \label{eq:training_data}
\end{equation}
A policy trained with $\D$ is denoted as $\pi_{\D}(a\mid o,q,\ell_t)$. Let $\mathrm{SR}_{t,s}$ be success rate for a pair $(t, s)$. For any nonempty evaluation pair set $\mathcal{E}$, we report $\mathrm{SR}(\mathcal{E})=\frac{1}{|\mathcal{E}|}\sum_{(t,s)\in\mathcal{E}}\mathrm{SR}_{t,s}.$

\subsection{Compositional Generalization}

In MTMS learning, as tasks and scenes expand, the number of pairs grows as $N_TN_S$, making exhaustive demonstration collection increasingly costly. In practice, different kitchens may provide demonstrations for different subsets of tasks. A policy should combine these experiences to execute tasks in kitchens where those tasks were never demonstrated. We formalize this \textit{compositional generalization} setting by assuming demonstrations are available for only a subset of source pairs, $\Pset\subsetneq\Fset$, with the \textbf{missing-pair set} defined as $\Mset=\Fset\setminus\Pset$. Every task is demonstrated in at least one source scene, and every source scene contains demonstrations of at least one task. \textit{Thus, training covers \textbf{every task} and \textbf{every scene}, while evaluation requires generalization to undemonstrated scene--task pairs.}

The policy is trained only on $\D_{\Pset}$. We report $\mathrm{SR}(\Pset)$ on demonstrated pairs, $\mathrm{SR}(\Mset)$ on missing pairs, and $\mathrm{SR}(\Fset)$ across the full grid. In particular, $\mathrm{SR}(\Mset)$ measures whether the policy can combine task knowledge acquired in other scenes with scene knowledge acquired through other tasks to execute an undemonstrated pair.

\paragraph{Optimistic all-pair reference.}
We also consider an optimistic data-availability regime~\cite{mandi2022cacti} where demonstrations cover every scene--task pair, $\Pset=\Fset$. We train $\pi_{\D_{\Fset}}$ on all source demonstrations and evaluate $\mathrm{SR}(\Fset)$. This setting measures MTMS performance under complete pair coverage and provides a reference for assessing the impact of missing demonstrations.

\subsection{Compositional Adaptation}
Deployment introduces new scenes beyond those used for source training. A household robot entering a new customer's kitchen should not require the customer to demonstrate its entire task set. Instead, demonstrations of a few tasks should help the robot adapt to the local fixtures, appearance, and spatial conditions. \textit{ Compositional adaptation} evaluates whether demonstrations of a few tasks can help a policy perform the full task set in a new scene. Unlike compositional generalization, the target scene
is absent from source training, and limited demonstrations from that scene are available for adaptation.

Formally, a new target scene $s^\star\notin\Sset$ shares the
same task set $\T$ with the source scenes, giving the
full target pair set $\Fset^\star=\T\times\{s^\star\}$.
Demonstrations are available for only $K$ tasks in
$s^\star$, whose pairs form
$\Pset^\star\subsetneq\Fset^\star$, with
$|\Pset^\star|=K$.
The remaining pairs form
$\Mset^\star=\Fset^\star\setminus\Pset^\star$.
We refer to the corresponding tasks as
\emph{demonstrated} and \emph{undemonstrated} tasks,
respectively.
This distinction applies only within the target scene:
all tasks are represented during source training.

To isolate adaptation to a new scene from the challenge
of missing source pairs, we initialize each strategy
from its policy $\pi_{\D_{\Fset}}$ trained on all
source pairs.
Following the common joint training approach of
Bridge Data~\cite{bridge}, adaptation uses the limited
target demonstrations $\D_{\Pset_\star}$ together
with all source demonstrations $\D_{\Fset}$.

We evaluate the adapted policy on all target pairs $\mathrm{SR}(\Fset^\star)$, together with $\mathrm{SR}(\Pset^\star)$ and $\mathrm{SR}(\Mset^\star)$. 
The former measures performance on tasks demonstrated
in the new scene; the latter measures transfer to tasks
without demonstrations there.
Together, these metrics assess whether adaptation
benefits the full task set beyond the demonstrated subset.

\subsection{Testbed}
\label{sec:testbed}
A controlled study of MTMS learning and compositional transfer requires demonstrations of multiple tasks within each scene and of the same tasks across different scenes.
The recently proposed RoboCasa365~\cite{robocasa365} meets these requirements by providing demonstrations of tasks across multiple kitchens. We select \underline{18} atomic tasks, including cabinet and drawer manipulation, appliance operation, and object relocation. \underline{Five} source scenes with different layouts and styles form a complete grid of 90 scene--task pairs. The optimistic all-pair regime uses demonstrations from all 90 pairs. For compositional generalization, we build three missing-pair sets, $\Mset_{10}$, $\Mset_{20}$, and
$\Mset_{30}$, by withholding all demonstrations for 10/20/30 pairs. The missing-pair sets are nested, $\Mset_{10}\subsetneq\Mset_{20}\subsetneq\Mset_{30}$.  For compositional adaptation, we reserve \underline{2} additional scenes excluded from source training. In each target scene, demonstrations of only $K$ tasks are available for adaptation, and evaluation covers all 18 tasks.

\section{Task-Scene Parameter Sharing}
\label{sec:sharing}

MTMS learning offers two complementary opportunities for knowledge sharing: (1) the same task can share behavioral structure across scenes, (2) different tasks can share knowledge of the visual and spatial conditions within a scene. However, success on demonstrated pairs does not establish that this knowledge can be shared with undemonstrated pairs.This motivates our central question:
\textit{How should a VLA organize task and scene knowledge to learn effectively from demonstrated pairs and generalize to undemonstrated ones?} 

Knowledge can be organized through prompts, features, or other modular components~\cite{jiang2023vima, wang2024customizable, zheng2026x}. Here, we investigate \textbf{parameter sharing}: which demonstrations update the same trainable parameters, and which scene--task pairs reuse those parameters at inference.


\subsection{Parameter Sharing Strategy Baselines}
\label{sec:sharing:strategies}
All strategies start from the same pre-trained VLA checkpoint and use the same available demonstrations $\D_{\Pset}$; they differ in how those demonstrations update the policy.
For task $t$ and scene $s$, define

\begin{equation}
    \D_t^{\mathrm{task}} = \bigcup_{s':(t,s')\in\Pset}\D_{t,s'}, 
    \quad 
    \D_s^{\mathrm{scene}} = \bigcup_{t':(t',s)\in\Pset}\D_{t',s}
\label{eq:sharing_data}
\end{equation}
$\D_t^{\mathrm{task}}$ and $\D_s^{\mathrm{scene}}$ contain the available demonstrations of task $t$ across scenes and of scene $s$ across tasks, respectively.

We instantiate global, task-specific, and scene-specific sharing with LoRA~\cite{lora}, using full fine-tuning as an additional reference. All LoRA strategies freeze the pretrained backbone. At each adapted weight matrix $W_0$, we learn an update $\Delta W=(\alpha/r)BA$, where $A$ and $B$ are trainable low-rank factors, $r$ is the rank, and $\alpha$ controls the scaling.

\paragraph{Joint full fine-tuning (Joint-FT).} The whole $\D_{\Pset}$ jointly update one shared set of VLA parameters. Every pair uses the same $W^{\mathrm{joint}}$, so demonstrations from any pairs can influence the parameters used to execute every other pairs. Joint-FT tests whether globally shared parameters can accommodate task and scene differences  without explicitly separating their trainable parameters.

\paragraph{Joint-LoRA~\cite{openvla}.}
All data in $\D_{\Pset}$ update one shared LoRA, and every pair uses $W_0+\Delta W^{\mathrm{shared}}$; $W_0$ is the pretrained weight. This retains the global sharing pattern of Joint FT while
restricting adaptation to low-rank parameter updates.

\paragraph{Task-specific LoRA (Task-LoRA)~\cite{coral}.} Task-LoRA trains one LoRA per task, shared across scenes.
At each selected matrix, only demonstrations in $\D_t^{\mathrm{task}}$ update $\Delta W_t^{\mathrm{task}}$, and every pair involving task $t$ uses $W_0+\Delta W_t^{\mathrm{task}}$.
For a missing pair $(t,s)$, the policy reuses the task LoRA learned from demonstrations of task $t$ in other scenes. The motivation of Task-LoRA is that a manipulation task shares core skill requirements across scenes. It permits specialization in that task by pooling demonstrations across scenes.

\paragraph{Scene-specific LoRA (Scene-LoRA).}Scene-LoRA trains one LoRA per scene, shared across tasks~\cite{wang2026all}.
Only $\D_s^{\mathrm{scene}}$ updates $\Delta W_s^{\mathrm{scene}}$, and every pair involving scene $s$ uses $W_0+\Delta W_s^{\mathrm{scene}}$.
For a missing pair $(t,s)$, the policy reuses the scene LoRA learned from demonstrations of other tasks in scene $s$. The motivation of Scene-LoRA is that tasks performed in the same kitchen share the same visual and spatial conditions. It pools their demonstrations to learn adjustments that may benefit multiple tasks within that scene.

As described in \autoref{sec:testbed}, evaluate these strategies on 90 scene--task pairs from RoboCasa365. GR00T N1.5~\cite{groot15} serves as the primary backbone.
Implementation details and additional results of $\pi_{0.5}$ are provided in the appendix.

\subsection{Compositional Generalization to Missing Pairs}
\label{sec:baseline_missing}
\begin{questionbox}
\textbf{Question:} Which parameter-sharing strategy best supports generalization to undemonstrated scene--task pairs?
\end{questionbox}

We train each strategy on $\D_{\Pset}$ and evaluate missing-pair success $\mathrm{SR}(\Mset)$ under $\Mset_{10}$, $\Mset_{20}$, and $\Mset_{30}$. Task-LoRA consistently achieves the highest missing-pair success among the evaluated baselines (\autoref{fig:baselines}). Scene-LoRA performs substantially worse and exhibits the largest performance gap between demonstrated and missing pairs.

A key distinction is the supervision received by the LoRA used for a missing pair $(t,s)$. Task-LoRA learns task $t$ directly from demonstrations in other scenes. These demonstrations share similar manipulation objective and common behavioral structure: opening a drawer, for example, typically involves grasping its handle and pulling along its motion axis. Although geometry and precise actions vary, this structure may support transfer to an undemonstrated scene.

In contrast, the LoRA for scene $s$ in Scene-LoRA receives supervision only from other tasks in that scene; demonstrations of task $t$ elsewhere a update separate LoRA. It must therefore support task $t$ using the frozen backbone and updates learned from different behaviors. Familiarity with a scene alone may be insufficient to bridge this gap.

\begin{questionbox}
\textbf{Question:} 
Which strategy performs best when every pair has demonstrations? 
\end{questionbox}

We train each strategy on $\D_{\Fset}$ and evaluate $\mathrm{SR}(\Fset)$ under the optimistic all-pair regime. Task-LoRA remains the strongest baseline, while Scene-LoRA performs worst (\autoref{fig:baselines}). Thus, Scene-LoRA's weakness persists even when every scene LoRA receives demonstrations of every task.

A plausible explanation lies in the behavioral similarity of demonstrations updating each LoRA. Task-LoRA shares parameters across pairs $(t,s)$ and $(t,s')$ with a similar manipulation objective. Their common action structure may encourage compatible gradients, allowing demonstrations across scenes to reinforce one another.

Scene-LoRA instead shares parameters across pairs $(t,s)$ and $(t',s)$ that may require distinct behaviors, such as pulling a drawer, rotating a stove knob, or relocating an object. Shared visual context does not necessarily imply compatible control objectives. Conflicting gradients could cause an update benefiting one task to increase another task's loss, leading to negative transfer~\cite{yu2020gradient}.

\paragraph{Opportunity for complementary sharing.}

Task-LoRA nevertheless leaves a potentially useful source of scene knowledge outside each task's LoRA. For a missing pair $(t,s)$, demonstrations of other tasks in scene $s$ cannot provide any information to the LoRA for task $t$. Scene-LoRA's weaker standalone performance does not rule out the value of this experience when combined with task-specific sharing. Instead, it motivates retaining task-specific LoRAs to model behavioral structure while adding scene-specific LoRAs that share scene knowledge across tasks. This combination may allow scene LoRAs to focus more on shared visual and spatial information, rather than having to model all task behaviors within a scene.

\begin{keytakeaway}
\textbf{Takeaway:} 
Task-LoRA is the strongest baseline for compositional generalization and all-pair MTMS learning. A complementary opportunity is to share scene knowledge across tasks while retaining task-specific LoRAs.
\end{keytakeaway}

\section{Compositional Scene--Task Adaptation}
\label{sec:method}

Motivated by the findings above, we propose \method,
\underline{Co}mpositional \underline{S}cene--\underline{T}ask
\underline{A}daptation, which jointly trains a task LoRA bank and a scene LoRA bank on a frozen VLA backbone. Each demonstration updates its corresponding task and scene LoRAs. Task LoRAs therefore receive supervision across scenes, while scene LoRAs receive supervision across tasks (\autoref{fig:baseline}). This complementary sharing structure enables knowledge learned from different demonstrated pairs to contribute to an undemonstrated combination.

\subsection{Composing Task and Scene LoRAs}

For each trainable weight $W_0$,
we introduce the task LoRA bank
$\{\Delta W_t^{\mathrm{task}}\}_{t\in\T}$
and scene LoRA bank
$\{\Delta W_s^{\mathrm{scene}}\}_{s\in\Sset}$.
A pair $(t,s)$ selects the corresponding LoRAs, giving
\begin{equation}
W_{t,s}
=
W_0
+
\underbrace{
\gamma_{\mathrm T}B_t^{\mathrm{task}}A_t^{\mathrm{task}}
}_{\Delta W_t^{\mathrm{task}}}
+
\underbrace{
\gamma_{\mathrm S}B_s^{\mathrm{scene}}A_s^{\mathrm{scene}}
}_{\Delta W_s^{\mathrm{scene}}}.
\label{eq:composition}
\end{equation}
Here, $\gamma_{\mathrm T}$ and $\gamma_{\mathrm S}$ are scaling factors following \autoref{sec:sharing:strategies}. The backbone weights $W_0$ remain frozen. For an input feature $h$, the layer computes $W_0h+\Delta W_t^{\mathrm{task}}h+\Delta W_s^{\mathrm{scene}}h$. Thus, both LoRAs contribute to the same policy forward pass, with \textbf{exactly one task LoRA and one scene LoRA active} at each selected matrix (\autoref{fig:baseline}).

\subsection{Joint Training with Selective Updates}

CoSTA trains both LoRA banks on $\D_{\Pset}$ using the VLA's original imitation-learning loss, without an auxiliary decomposition objective. Each demonstration from pair $(t,s)$ activates and updates only $\Delta W_t^{\mathrm{task}}$ and $\Delta W_s^{\mathrm{scene}}$; all other LoRAs remain unchanged for that demonstration. For example, a demonstration of Task~3 in Scene~2 updates only the Task~3 and Scene~2 LoRAs (\autoref{fig:baseline}). The same Task~3 LoRA is updated by demonstrations of that task in other scenes, while the same Scene~2 LoRA is updated by demonstrations of other tasks in that scene. This rule applies to both missing-pair training, $\Pset\subsetneq\Fset$, and all-pair training, $\Pset=\Fset$.

\subsection{Inductive Bias for Scene--Task Decomposition}

Cross-pair reuse encourages the two banks to learn complementary roles. Each task LoRA is trained with multiple scene LoRAs, and each scene LoRA is trained with multiple task LoRAs. A task LoRA must therefore remain useful across scenes, while a scene LoRA must support multiple tasks. This structure distinguishes \method from standalone Scene-LoRA, where each scene LoRA must support all task behaviors without task-specific LoRAs. In \method, task LoRAs can capture reusable behaviors, such as how to open a drawer, while scene LoRAs can capture adjustments shared across tasks, such as appearance and fixture configuration.

An update to a task LoRA affects its combinations with every scene LoRA, and an update to a scene LoRA affects its combinations with every task LoRA. Joint training therefore discourages specialization to a single task-scene LoRA combination and favors updates that remain useful across combinations. This provides an \emph{inductive bias} toward separating reusable task knowledge from shared scene knowledge, without explicitly enforcing disentanglement.

\subsection{Compositional Generalization}
For a missing source pair $(t,s)\in\Mset$, \method composes the learned task and scene LoRAs using \autoref{eq:composition}, \textit{without additional training}. The task LoRA has been trained on task $t$ in other scenes, while the scene LoRA has been trained on other tasks in scene $s$. 
For example, an undemonstrated Task~3 in Scene~1 uses the learned Task~3 and Scene~1 LoRAs on the frozen backbone (\autoref{fig:baseline}). Although these LoRAs have never been trained together, each has been trained with other partners. Their composition combines the task-based and scene-based sharing structures used separately by the standalone baselines.

\subsection{Compositional Adaptation}
For a new scene $s^\star\notin\Sset$, we initialize CoSTA from its all-pair source model and introduce a new scene LoRA $\Delta W_{s^\star}^{\mathrm{scene}}$. The learned task bank already covers all target tasks. Following \autoref{sec:setup}, adaptation uses limited target demonstrations $\D_{\Pset^\star}$ together with all source demonstrations $\D_{\Fset}$. Each demonstration activates only its corresponding task and scene LoRAs. A new scene demonstration of task $t$ updates its task LoRA and the new scene LoRA. For source demonstrations, we examine alternative update strategies for the corresponding task and source-scene LoRAs in the ablations of \autoref{sec:eval}. At evaluation, every task $t\in\T$ uses
\begin{equation}
W_{t,s^\star}
=
W_0
+
\Delta W_t^{\mathrm{task}}
+
\Delta W_{s^\star}^{\mathrm{scene}}.
\label{eq:costa_adaptation}
\end{equation}

For a task without demonstrations in the new scene, its task LoRA receives no supervision from that task in the new scene, but is composed with the new scene LoRA learned from demonstrated tasks. Sharing this scene LoRA across all tasks allows limited target demonstrations to potentially benefit the full task set.


\section{Experimental Results}
\label{sec:eval}
\begin{table}[t]
\centering
\footnotesize
\setlength{\tabcolsep}{2pt}
\renewcommand{\arraystretch}{1.12}
\vspace{-4mm}
\caption{\small \textbf{Compositional generalization and all-pair MTMS learning.} Success rates on all ($\Fset$), demonstrated ($\Pset$), and missing ($\Mset$) scene--task pairs across three settings. Parentheses report differences from Joint-FT. \method improves both demonstrated- and missing-pairs across all settings and its gains persist under complete demonstration coverage (all-pair).}
\label{tab:source}

\begin{tabular*}{\columnwidth}{@{\extracolsep{\fill}}llccccc@{}}
\toprule
Setting & Eval.
& \shortstack{Joint\\FT}
& \shortstack{Joint\\LoRA}
& \shortstack{Scene\\LoRA}
& \shortstack{Task\\LoRA}
& \method \\
\midrule

All-pair & $\Fset$ & 73.8
& \srneg{70.3}{-3.5}
& \srneg{65.5}{-8.3}
& \srpos{75.1}{+1.3}
& \srpos{\textbf{80.0}}{+6.2} \\

\midrule
$\Mset_{10}$ & $\Fset$ & 71.7
& \srneg{69.9}{-1.8}
& \srneg{62.2}{-9.5}
& \srpos{74.4}{+2.7}
& \srpos{\textbf{77.2}}{+5.5} \\

& $\Pset$ & 72.4
& \srneg{70.6}{-1.8}
& \srneg{65.7}{-6.7}
& \srpos{74.8}{+2.4}
& \srpos{\textbf{77.3}}{+4.9} \\

& $\Mset$ & 66.2
& \srneg{63.8}{-2.4}
& \srneg{34.4}{-31.8}
& \srpos{71.2}{+5.0}
& \srpos{\textbf{76.4}}{+10.2} \\

\midrule
$\Mset_{20}$ & $\Fset$ & 70.1
& \srneg{66.6}{-3.5}
& \srneg{57.9}{-12.2}
& \srpos{71.5}{+1.4}
& \srpos{\textbf{76.0}}{+5.9} \\

& $\Pset$ & 73.0
& \srneg{69.4}{-3.6}
& \srneg{65.9}{-7.1}
& \srpos{74.5}{+1.5}
& \srpos{\textbf{78.8}}{+5.8} \\

& $\Mset$ & 59.8
& \srneg{56.8}{-3.0}
& \srneg{29.7}{-30.1}
& \srpos{60.8}{+1.0}
& \srpos{\textbf{66.3}}{+6.5} \\

\midrule
$\Mset_{30}$ & $\Fset$ & 68.2
& \srneg{66.0}{-2.2}
& \srneg{54.2}{-14.0}
& \srpos{69.4}{+1.2}
& \srpos{\textbf{73.9}}{+5.7} \\

\multicolumn{1}{c}{} & $\Pset$ & 71.2
& \srneg{68.8}{-2.4}
& \srneg{64.5}{-6.7}
& \srpos{72.7}{+1.5}
& \srpos{\textbf{76.1}}{+4.9} \\

& $\Mset$ & 62.1
& \srneg{60.4}{-1.7}
& \srneg{33.7}{-28.4}
& \srpos{62.9}{+0.8}
& \srpos{\textbf{69.5}}{+7.4} \\

\bottomrule
\end{tabular*}
\end{table}
We evaluate whether \method improves compositional generalization, all-pair MTMS learning, and compositional adaptation to new scenes. We report success rates using 50 rollouts per scene--task pair, with GR00T N1.5 as the primary backbone. Implementation details and additional results with $\pi_{0.5}$ are provided in the appendix.

\subsection{Compositional Generalization}

\begin{questionbox}
\textbf{Question:} Do task-specific and scene-specific sharing
provide complementary benefits?
\end{questionbox}

\paragraph{Benefits on missing pairs.}
\autoref{tab:source} shows that \method achieves the highest missing-pair success under all three settings. These scores exceed Task-LoRA, the strongest baseline, by 5.2\%, 5.5\%, and 6.6\%, and Joint-FT by 10.2\%, 6.5\%, and 7.4\%. For each missing pair, the corresponding task and scene LoRAs were never trained in that combination. Nevertheless, composing their learned updates improves performance without additional training. These results support the value of combining task knowledge
learned across scenes with scene knowledge learned across tasks.

\paragraph{Benefits extend to demonstrated pairs.}
\method also exceeds Task-LoRA on demonstrated pairs by 2.5\%, 4.3\%, and 3.4\% under the three settings, respectively. Thus, improved generalization does not come at the expense of demonstrated pair performance. These results suggest that complementary sharing also improves learning
from the available demonstrations, benefiting both demonstrated behaviors and transfer to undemonstrated combinations.

With demonstrations covering all 90 scene--task pairs,
\method achieves 80.0\% success, compared with 75.1\% for
Task-LoRA and 73.8\% for Joint-FT (\autoref{tab:source}).
Its advantages therefore persist under
complete demonstration coverage. Although Scene-LoRA alone
performs poorly, scene-specific sharing remains useful when
combined with task-specific LoRAs. This finding supports
\method as an effective parameter-sharing strategy for
MTMS learning, including settings where no pairs are missing.

\begin{keytakeaway}
\textbf{Takeaway:} 
Task and scene sharing provide complementary benefits:
\method improves both demonstrated- and missing-pair
performance across all three masks. Its gains persist
under complete demonstration coverage, supporting its
value for both compositional generalization and
all-pair MTMS learning.
\end{keytakeaway}

\subsection{Compositional Adaptation}
\label{sec:adaptation_results}
\begin{figure}[t]
\centering
\includegraphics[width=\columnwidth]{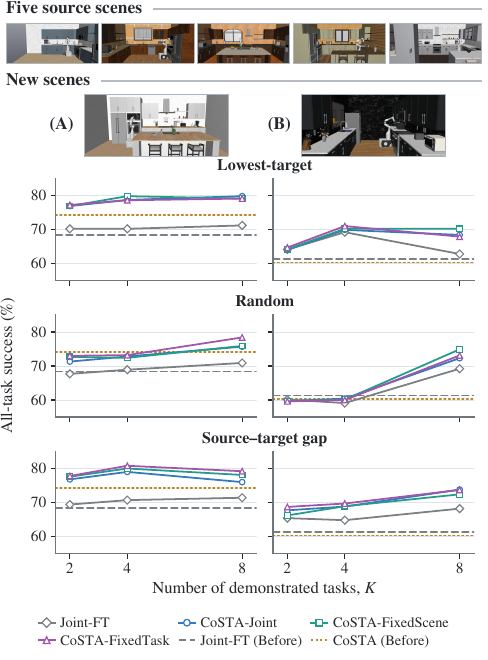}
\vspace{-8mm}
\caption{\small \textbf{Compositional adaptation to new scenes.} Each row is a new scene task selection strategy. Dashed and dotted lines: Joint-FT and \method before adaptation.  \method generally outperforms Joint-FT across scenes, task selections, and adaptation variants. }
\vspace{-3mm}
\label{fig:newscene}
\end{figure}

\begin{questionbox}
\textbf{Question:} Can adapting \method on a few tasks support other tasks in a new scene?
\end{questionbox}

\noindent We adapt to two new scenes (A \& B) with demonstrations of
$K\in\{2,4,8\}$ tasks and all source demonstrations,
and evaluate all 18 tasks. We compare three task-selection
strategies: \textbf{Lowest-target} selects tasks with the lowest
pre-adaptation success in the new scene; \textbf{Random} uses
a fixed random selection across target scenes;
\textbf{Source--target gap} selects tasks with the largest
success-rate drop from the source scenes to the new scene. To examine which learned components should remain trainable,
we compare three \method variants: \textbf{CoSTA-Joint} updates all task and scene LoRAs.
\textbf{CoSTA-FixedScene} updates all task LoRAs and the
new-scene LoRA while freezing source-scene LoRAs.
\textbf{CoSTA-FixedTask} updates demonstrated-task LoRAs
and all scene LoRAs while freezing undemonstrated-task LoRAs.

\begin{table}[t]
  \centering
  \caption{\small \textbf{Lowest-target task selection.}
  Success rate on demonstrated and undemonstrated tasks. \method improves over Joint-FT including undemonstrated tasks. Other selections' results are provided in appendix. }
  \vspace{-3mm}
  \label{tab:lowest-target-anchors}

  \scriptsize
  \setlength{\tabcolsep}{2pt}
  \renewcommand{\arraystretch}{1.15}
  \begin{tabular*}{\columnwidth}
    {@{\extracolsep{\fill}}ll*{6}{r}@{}}
    \toprule
    \multirow{2}{*}{Scene} & \multirow{2}{*}{Method}
      & \multicolumn{2}{c}{$K=2$}
      & \multicolumn{2}{c}{$K=4$}
      & \multicolumn{2}{c}{$K=8$} \\
    \cmidrule(lr){3-4}\cmidrule(lr){5-6}\cmidrule(lr){7-8}
      & & Demo & Undemo & Demo & Undemo & Demo & Undemo \\
    \midrule
    \multirow{4}{*}{\textbf{A}}
      & Joint-FT
      & 40.0 & 74.0 & 47.5 & 76.7 & 58.3 & 81.6 \\
      & Task-LoRA & 47.0 & 77.8 & 60.5 &80.1 & 63.2 &87.0\\
    \dashcline{2-8}
      & CoSTA-Joint
      & \textbf{58.0} & 79.3 & 61.5 & 83.6 & 69.5 & \textbf{88.0} \\
      & CoSTA-FixedScene
      & 52.0 & \textbf{80.0} & \textbf{63.0} & \textbf{84.6}
      & \textbf{70.0} & 86.4 \\
      & CoSTA-FixedTask
      & 55.0 & {80.0} & 60.0 & 83.9 & 68.8 & 87.4 \\
    \midrule
    \multirow{4}{*}{\textbf{B}}
      & Joint-FT
      & \textbf{38.0} & 67.4 & 47.5 & 75.4 & 47.8 & 74.8 \\
      & Task-LoRA & 37.0 & 67.8 & 48.0 & 74.9 & 49.8 & \textbf{80.2}\\
    \dashcline{2-8}
      & CoSTA-Joint
      & 33.0 & 67.9 & 50.0 & 75.6 & 59.3 & 75.8 \\
      & CoSTA-FixedScene
      & 37.0 & 67.6 & \textbf{50.5} & 75.9
      & \textbf{61.8} & {77.0} \\
      & CoSTA-FixedTask
      & 36.0 & \textbf{68.3} & 49.0 & \textbf{77.3} & 58.3 & 75.6 \\
    \bottomrule
  \end{tabular*}
  \vspace{-3mm}
\end{table}

\paragraph{Adaptation extends to undemonstrated tasks.}
CoSTA generally achieves higher all-task success than Joint-FT across both new scenes and all task-selection strategies (\autoref{fig:newscene}). Under Lowest-target selection, all three variants also outperform Joint-FT on undemonstrated tasks in both scenes (\autoref{tab:lowest-target-anchors}), showing that the new-scene LoRA learned from a subset of tasks can be composed with existing task LoRAs to support undemonstrated tasks in the new scene.

\paragraph{Updating all adapters is unnecessary.}
CoSTA-FixedScene and CoSTA-FixedTask are competitive with, and often outperform, CoSTA-Joint, although no variant consistently dominates. In particular, CoSTA-FixedTask achieves strong undemonstrated-task performance while keeping their task LoRA frozen. This suggests that the learned new-scene LoRA can support tasks without new-scene demonstrations by composing with their existing task LoRAs, even when those task LoRAs remain frozen.

\paragraph{Task selection can matter more than task coverage.}
No selection strategy consistently dominates across scenes and demonstration budgets (\autoref{fig:newscene}). Selecting a few informative tasks can outperform demonstrating more tasks chosen by another strategy, suggesting that task choice can matter more than task count. This motivates task-selection criteria that account for
transfer to the full target task set~\cite{dass2026datamil}.

\begin{keytakeaway}
\textbf{Takeaway:}
\method can learn a shared new-scene LoRA from a few demonstrated tasks and compose it with existing task LoRAs to support undemonstrated tasks. Effective adaptation depends on which tasks are demonstrated, motivating task selection as a promising direction for improving transfer.
\end{keytakeaway}

We provide additional analysis in the appendix.

\section{Conclusion}
We studied how pretrained VLAs can share knowledge across tasks and scenes under incomplete demonstration coverage. Our controlled study motivates \method, which composes task-specific and scene-specific LoRAs on a frozen backbone to support generalization to missing task--scene pairs and adaptation to new scenes from a few demonstrated tasks. Our study is limited to controlled simulation with known task and scene identities, leaving broader real-world validation and principled task selection for future work.

{\small
\bibliographystyle{ieeenat_fullname}
\bibliography{references}

@inproceedings{synpo,
 title={Synthesized Policies for Transfer and Adaptation across Tasks and Environments},
 author={Hu, Hexiang and Chen, Liyu and Gong, Boqing and Sha, Fei},
 booktitle={Advances in Neural Information Processing Systems}, volume={31}, year={2018}}

@article{bridge,
 title={Bridge Data: Boosting Generalization of Robotic Skills with Cross-Domain Datasets},
 author={Ebert, Frederik and Yang, Yanlai and Schmeckpeper, Karl and Bucher, Bernadette and Georgakis, Georgios and Daniilidis, Kostas and Finn, Chelsea and Levine, Sergey},
 journal={arXiv preprint arXiv:2109.13396}, year={2021}}

@inproceedings{datacollection,
 title={Efficient Data Collection for Robotic Manipulation via Compositional Generalization},
 author={Gao, Jensen and Xie, Annie and Xiao, Ted and Finn, Chelsea and Sadigh, Dorsa},
 booktitle={Robotics: Science and Systems}, year={2024}}

@article{mai2024fine,
  title={Fine-tuning is fine, if calibrated},
  author={Mai, Zheda and Chowdhury, Arpita and Zhang, Ping and Tu, Cheng-Hao and Chen, Hong-You and Pahuja, Vardaan and Berger-Wolf, Tanya and Gao, Song and Stewart, Charles and Su, Yu and others},
  journal={Advances in neural information processing systems},
  volume={37},
  pages={136084--136119},
  year={2024}
}

@inproceedings{dart,
 title={Domain Arithmetic: One-Shot {VLA} Adaptation under Environmental Shifts},
 author={Kang, Taewook and Kim, Taeheon and Shin, Donghyun and Choi, Jonghyun},
 booktitle={European Conference on Computer Vision}, year={2026}, note={arXiv:2607.00666}}

@article{coral,
 title={{CORAL}: Scalable Multi-Task Robot Learning via {LoRA} Experts},
 author={Luo, Yuankai and Chen, Woping and Liang, Tong and Li, Zhenguo},
 journal={arXiv preprint arXiv:2603.09298}, year={2026}}

@inproceedings{lora,
 title={{LoRA}: Low-Rank Adaptation of Large Language Models},
 author={Hu, Edward J. and Shen, Yelong and Wallis, Phillip and Allen-Zhu, Zeyuan and Li, Yuanzhi and Wang, Shean and Wang, Lu and Chen, Weizhu},
 booktitle={International Conference on Learning Representations}, year={2022}}

@inproceedings{pi05,
 title={{$\pi_{0.5}$}: A Vision-Language-Action Model with Open-World Generalization},
 author={{Physical Intelligence} and Black, Kevin and Brown, Noah and Darpinian, James and Dhabalia, Karan and Driess, Danny and others},
 booktitle={Conference on Robot Learning}, year={2025}}

@inproceedings{pi0,
  title = {{$\pi_0$}: A Vision-Language-Action Flow Model for General Robot Control},
  author = {Black, Kevin and Brown, Noah and Driess, Danny and Esmail, Adnan and Equi, Michael Robert and Finn, Chelsea and Fusai, Niccolo and Groom, Lachy and Hausman, Karol and Ichter, Brian and Jakubczak, Szymon and Jones, Tim and Ke, Liyiming and Levine, Sergey and Li-Bell, Adrian and Mothukuri, Mohith and Nair, Suraj and Pertsch, Karl and Shi, Lucy Xiaoyang and Smith, Laura and Tanner, James and Vuong, Quan and Walling, Anna and Wang, Haohuan and Zhilinsky, Ury},
  booktitle = {Proceedings of Robotics: Science and Systems},
  year = {2025},
  doi = {10.15607/RSS.2025.XXI.010},
  url = {https://roboticsproceedings.org/rss21/p010.html}
}

@inproceedings{devin2017learning,
  title={Learning modular neural network policies for multi-task and multi-robot transfer},
  author={Devin, Coline and Gupta, Abhishek and Darrell, Trevor and Abbeel, Pieter and Levine, Sergey},
  booktitle={2017 IEEE international conference on robotics and automation (ICRA)},
  pages={2169--2176},
  year={2017},
  organization={IEEE}
}

@inproceedings{zheng2026x,
  title={X-vla: Soft-prompted transformer as scalable cross-embodiment vision-language-action model},
  author={Zheng, Jinliang and Li, Jianxiong and Wang, Zhihao and Liu, Dongxiu and Kang, Xirui and Feng, Yuchun and Zheng, Yinan and Zou, Jiayin and Chen, Yilun and Zeng, Jia and others},
  booktitle={International Conference on Learning Representations},
  volume={2026},
  pages={60580--60606},
  year={2026}
}

@inproceedings{wang2024customizable,
  title={Customizable combination of parameter-efficient modules for multi-task learning},
  author={Wang, Haowen and Sun, Tao and Jin, Congyun and Wang, Yingbo and Fan, Yibo and Xu, Yunqi and Du, Yuliang and Fan, Cong},
  booktitle={International Conference on Learning Representations},
  volume={2024},
  pages={2504--2525},
  year={2024}
}

@article{jiang2023vima,
  title={VIMA: Robot manipulation with multimodal prompts},
  author={Jiang, Yunfan and Gupta, Agrim and Zhang, Zichen and Wang, Guanzhi and Dou, Yongqiang and Chen, Yanjun and Fei-Fei, Li and Anandkumar, Anima and Zhu, Yuke and Fan, Linxi},
  year={2023}
}

@article{yang2026same,
  title={Same Scene, Different Task: Skill Alignment for Compositional Generalization in VLAs},
  author={Yang, Taegeun and Na, Youngju and Cho, Yoonki and Yoon, Sung-Eui},
  journal={arXiv preprint arXiv:2610.00524},
  year={2026}
}

@article{nasiriany2024robocasa,
  title={Robocasa: Large-scale simulation of everyday tasks for generalist robots},
  author={Nasiriany, Soroush and Maddukuri, Abhiram and Zhang, Lance and Parikh, Adeet and Lo, Aaron and Joshi, Abhishek and Mandlekar, Ajay and Zhu, Yuke},
  journal={arXiv preprint arXiv:2406.02523},
  year={2024}
}

@article{kim2025fine,
  title={Fine-tuning vision-language-action models: Optimizing speed and success},
  author={Kim, Moo Jin and Finn, Chelsea and Liang, Percy},
  journal={arXiv preprint arXiv:2502.19645},
  year={2025}
}

@inproceedings{dass2026datamil,
  title={Datamil: Selecting data for robot imitation learning with datamodels},
  author={Dass, Shivin and Khaddaj, Alaa and Engstrom, Logan and Madry, Aleksander and Ilyas, Andrew and Mart{\'\i}n-Mart{\'\i}n, Roberto},
  booktitle={International Conference on Learning Representations},
  volume={2026},
  pages={1311--1336},
  year={2026}
}

@article{yang2020multi,
  title={Multi-task reinforcement learning with soft modularization},
  author={Yang, Ruihan and Xu, Huazhe and Wu, Yi and Wang, Xiaolong},
  journal={Advances in Neural Information Processing Systems},
  volume={33},
  pages={4767--4777},
  year={2020}
}

@article{wang2026all,
  title={All-day multi-scenes lifelong vision-and-language navigation with tucker adaptation},
  author={Wang, Xudong and Li, Gan and Liu, Zhiyu and Wang, Yao and Liu, Lianqing and Han, Zhi},
  journal={arXiv preprint arXiv:2603.14276},
  year={2026}
}

@article{sun2022paco,
  title={Paco: Parameter-compositional multi-task reinforcement learning},
  author={Sun, Lingfeng and Zhang, Haichao and Xu, Wei and Tomizuka, Masayoshi},
  journal={Advances in Neural Information Processing Systems},
  volume={35},
  pages={21495--21507},
  year={2022}
}

@article{yu2020gradient,
  title={Gradient surgery for multi-task learning},
  author={Yu, Tianhe and Kumar, Saurabh and Gupta, Abhishek and Levine, Sergey and Hausman, Karol and Finn, Chelsea},
  journal={Advances in neural information processing systems},
  volume={33},
  pages={5824--5836},
  year={2020}
}

@article{gao2024efficient,
  title={Efficient data collection for robotic manipulation via compositional generalization},
  author={Gao, Jensen and Xie, Annie and Xiao, Ted and Finn, Chelsea and Sadigh, Dorsa},
  journal={arXiv preprint arXiv:2403.05110},
  year={2024}
}

@article{brohan2023rt,
  title={Rt-2: Vision-language-action models transfer web knowledge to robotic control},
  author={Brohan, Anthony and Brown, Noah and Carbajal, Justice and Chebotar, Yevgen and Chen, Xi and Choromanski, Krzysztof and Ding, Tianli and Driess, Danny and Dubey, Avinava and Finn, Chelsea and others},
  journal={arXiv preprint arXiv:2307.15818},
  year={2023}
}

@inproceedings{bharadhwaj2024roboagent,
  title={Roboagent: Generalization and efficiency in robot manipulation via semantic augmentations and action chunking},
  author={Bharadhwaj, Homanga and Vakil, Jay and Sharma, Mohit and Gupta, Abhinav and Tulsiani, Shubham and Kumar, Vikash},
  booktitle={2024 IEEE International Conference on Robotics and Automation (ICRA)},
  pages={4788--4795},
  year={2024},
  organization={IEEE}
}

@article{groot,
 title={{GR00T N1}: An Open Foundation Model for Generalist Humanoid Robots},
 author={{NVIDIA} and Bjorck, Johan and Casta{\~n}eda, Fernando and Cherniadev, Nikita and Da, Xingye and Ding, Runyu and others},
 journal={arXiv preprint arXiv:2503.14734}, year={2025}}

@misc{groot15,
 title={{GR00T-N1.5-3B}: Official Model Card}, author={{NVIDIA}}, year={2025},
 howpublished={Hugging Face model release}, note={Model identifier: nvidia/GR00T-N1.5-3B}}

@inproceedings{robocasa365,
 title={{RoboCasa365}: A Large-Scale Simulation Framework for Training and Benchmarking Generalist Robots},
 author={Nasiriany, Soroush and Nasiriany, Sepehr and Maddukuri, Abhiram and Zhu, Yuke},
 booktitle={International Conference on Learning Representations}, year={2026}}

@article{openvla,
 title={{OpenVLA}: An Open-Source Vision-Language-Action Model},
 author={Kim, Moo Jin and Pertsch, Karl and Karamcheti, Siddharth and Xiao, Ted and Balakrishna, Ashwin and Nair, Suraj and others},
 journal={arXiv preprint arXiv:2406.09246}, year={2024}}

@article{mandi2022cacti,
  title={Cacti: A framework for scalable multi-task multi-scene visual imitation learning},
  author={Mandi, Zhao and Bharadhwaj, Homanga and Moens, Vincent and Song, Shuran and Rajeswaran, Aravind and Kumar, Vikash},
  journal={arXiv preprint arXiv:2212.05711},
  year={2022}
}

@inproceedings{wang2026tuka,
  title         = {All-day Multi-scenes Lifelong Vision-and-Language Navigation with Tucker Adaptation},
  author        = {Wang, Xudong and Li, Gan and Liu, Zhiyu and Wang, Yao and Liu, Lianqing and Han, Zhi},
  booktitle     = {International Conference on Learning Representations (ICLR)},
  year          = {2026},
  eprint        = {2603.14276},
  archivePrefix = {arXiv},
  primaryClass  = {cs.CV}
}
}
\clearpage
\setcounter{page}{1}
\maketitlesupplementary
This supplement expands on the main paper's related work,
experimental setup, and results, and discusses the scope of the
study and directions for future work.

\begin{itemize}
    \item \cref{app:related-work} reviews related work and
    explains how our study differs from prior approaches.
    \item \cref{app:setup} details the tasks and scenes,
    demonstration coverage, transfer protocols, task selection,
    training configurations, and evaluation metrics.
    \item \cref{app:results} presents additional GR00T results along with the $\pi_{0.5}$
    comparison for all-pair learning and compositional generalization.
    \item \cref{app:limitations} discusses directions for improving
    task selection and extending compositional transfer to
    longer-horizon tasks, physical robots, and factors beyond
    tasks and scenes.
\end{itemize}
\appendix
\renewcommand{\thetable}{A\arabic{table}}
\renewcommand{\thefigure}{A\arabic{figure}}
\renewcommand{\theequation}{A\arabic{equation}}
\section{Detailed Related Work}
\label{app:related-work}

\subsection{Multi-Task Multi-Scene (MTMS) Robot Learning}
Learning one policy that supports several behaviors across different environments has a substantial history in robot learning. CACTI~\cite{mandi2022cacti} explicitly studies multi-task multi-scene visual imitation learning in kitchens. Its framework combines data collection, generative augmentation, pretrained visual representations, and policy training to scale manipulation across tasks and layouts. RoboAgent~\cite{bharadhwaj2024roboagent} likewise learns diverse kitchen manipulation skills, using semantic augmentation and action chunking to improve generalization from a limited demonstration budget. Building on these efforts, we compare parameter-sharing strategies
in pretrained VLAs within a fixed task--scene testbed, controlling
demonstration coverage to study compositional generalization and
adaptation.

Bridge Data~\cite{bridge} provides a particularly relevant connection between task diversity and domain diversity. Its multi-task, multi-domain dataset supports joint training with demonstrations collected in a target domain. It studies a closely related transfer setting: demonstrations of a few tasks in a new target domain help a policy execute other tasks that were demonstrated only in source domains. Its ``zero-shot transfer with target support'' setting therefore
closely relates to our compositional adaptation protocol.
We investigate this transfer problem in pretrained VLAs, comparing how different parameter-sharing strategies extend adaptation beyond the demonstrated target tasks. We additionally study compositional generalization to missing
combinations of known source tasks and scenes.

RoboCasa365~\cite{robocasa365} provides a large-scale simulation
platform for household manipulation and examines how task diversity,
data scale, and environment variation affect policy performance.
We construct a fixed task--scene testbed from this platform to
study compositional transfer in MTMS learning, matching task
identities, scenes, available demonstrations, and evaluation pairs
across methods. This controlled comparison complements large-scale
benchmark studies by examining how the organization of trainable
parameters affects transfer under matched demonstration coverage.
We detail the testbed construction in \autoref{app:setup}.

\subsection{Compositional Policies and Missing Combinations}
Devin et al.~\cite{devin2017learning} decompose policies into
task-specific and robot-specific modules, enabling transfer to
robot--task combinations absent from training. Their factorization
shares task knowledge across embodiments and embodiment knowledge across
tasks. We instead study task--scene composition: reusing a task across
different kitchens and sharing information about a kitchen across
different tasks, while keeping the robot embodiment fixed.

SynPo~\cite{synpo} directly studies learning from sparse task--environment pairs and transferring to missing combinations and new environments. It synthesizes policies from task and environment embeddings, using training procedures that encourage their separation. CoSTA realizes task--scene composition through
a different mechanism: two banks of low-rank weight updates added to a shared, frozen VLA backbone. Each demonstration updates its corresponding task and scene adapters, and an undemonstrated pair reuses these adapters in a new combination. This sharing structure is learned using the backbone's original imitation-learning
objective, without a separate objective for disentangling task and scene representations. Our study examines how such explicit composition compares with global, task-specific, and scene-specific parameter sharing when adapting pretrained VLAs.

Soft modularization~\cite{yang2020multi} and
PaCo~\cite{sun2022paco} also investigate structured sharing across
tasks. Soft modularization learns routing through shared network
modules, while PaCo constructs task policies by interpolating a
shared parameter basis. In these approaches, the central question
is how tasks reuse policy components. CoSTA explicitly organizes
sharing along two observed axes: each task adapter is reused across
scenes, and each scene adapter is reused across tasks. This structure
allows demonstrations of other tasks in a scene to influence the
policy for a missing pair through its scene adapter, while preserving
task specialization through its task adapter.

\begin{figure*}[t]
  \centering
  \includegraphics[width=\textwidth]{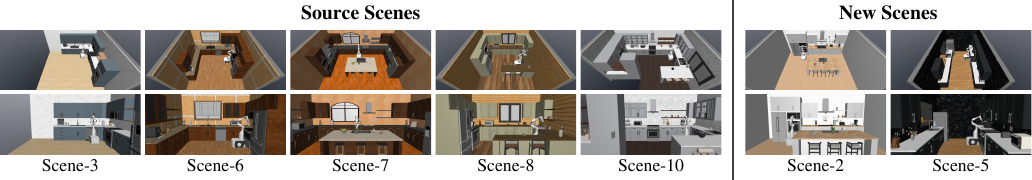}
  \caption{Kitchen scenes used in our experiments. Each scene pairs one RoboCasa365 kitchen layout
    with one visual style (Scene-$k$ uses layout $k$ and style $k$).
    \textbf{Top:} an elevated view of the room layout, with the walls facing the camera removed.
    \textbf{Bottom:} an eye-level view of the same scene.
    \textbf{Left:} the five source scenes; their 18 tasks form the 90 scene--task pairs used for
    compositional generalization and the all-pair reference.
    \textbf{Right:} the two new scenes, excluded from source training and used for compositional
    adaptation; Scene-2 and Scene-5 are new scenes A and B in the main paper.
    All images are rendered with identical settings; Scene-5 is dark by design and is shown without
    brightening.}
  \label{fig:scene_overview}
\end{figure*}

Other studies consider different units of composition.
Gao et al.~\cite{datacollection} investigate data collection for
generalization to unseen combinations of environmental factors.
CRAFT~\cite{yang2026same} targets undemonstrated skill combinations
in VLAs through counterfactual observation--instruction pairs and
skill-representation alignment. Our task repertoire remains fixed:
the missing combination is a known task paired with a scene in
which that task has no demonstrations. CoSTA addresses this gap
through task--scene parameter sharing, without requiring
counterfactual training pairs or a skill-alignment objective.

Our contribution is a controlled study of how parameter sharing
supports these forms of transfer in pretrained VLAs. We match
tasks, scenes, demonstration availability, and evaluation pairs
across sharing strategies, and examine both generalization to
missing source pairs and adaptation to new scenes using
demonstrations of only a subset of tasks. CoSTA provides a simple
two-bank implementation that connects task specialization with
scene information shared across tasks.

\subsection{Pretrained VLAs and Parameter-Efficient Specialization}

Pretrained vision--language--action models (VLAs) provide a common
starting point for learning manipulation behavior.
OpenVLA~\cite{openvla} demonstrates effective adaptation through
low-rank fine-tuning. GR00T N1~\cite{groot} combines
vision--language processing with action generation, and its
N1.5 release~\cite{groot15} provides our primary pretrained
checkpoint. $\pi_{0.5}$~\cite{pi05} uses heterogeneous co-training
to support generalization across tasks and environments.
Our study examines how to organize downstream updates to these
models when demonstrations cover only some task--scene combinations.

LoRA~\cite{lora} represents weight updates through low-rank factors while keeping pretrained weights frozen. Beyond reducing the
number of trainable parameters, it provides a mechanism for
controlling which demonstrations update which policy components.
A single shared LoRA pools supervision across all pairs;
task-specific LoRAs pool supervision across scenes;
scene-specific LoRAs pool supervision across tasks.
CoSTA combines the latter two sharing patterns through separate
task and scene LoRA banks. Our comparison therefore examines
how the allocation and reuse of adaptation parameters affect
transfer under matched demonstration coverage.

CORAL~\cite{coral} equips a frozen VLA with task-specific LoRA
experts and routes instructions to the corresponding expert.
This design motivates our Task-LoRA baseline, in which each task
LoRA is trained across that task's demonstrated scenes.
However, demonstrations of another task do not update this
LoRA. CoSTA introduces an additional component: a scene LoRA that receives supervision from multiple tasks in the same scene.
Consequently, demonstrating one task can update the scene
component used to execute other tasks, including those without
demonstrations in that scene. Our comparison with Task-LoRA tests
whether this cross-task sharing improves transfer while retaining
task-specific adaptation.

\subsection{Factorized Adapters and Adaptation to New Environments}

Prior work also combines shared and specialized adaptation
components. C-Poly~\cite{wang2024customizable} combines shared and
task-specific low-rank skills through learned assignments for
language-model multi-task learning. CoSTA instead indexes its
components by two known attributes: task identity and scene
identity. Each task LoRA is reused across scenes, and each
scene LoRA is reused across tasks. This organization directly
defines the policy for an undemonstrated pair by composing its
corresponding task and scene LoRAs.

\begin{figure*}[t]
  \centering
  \includegraphics[width=\textwidth]{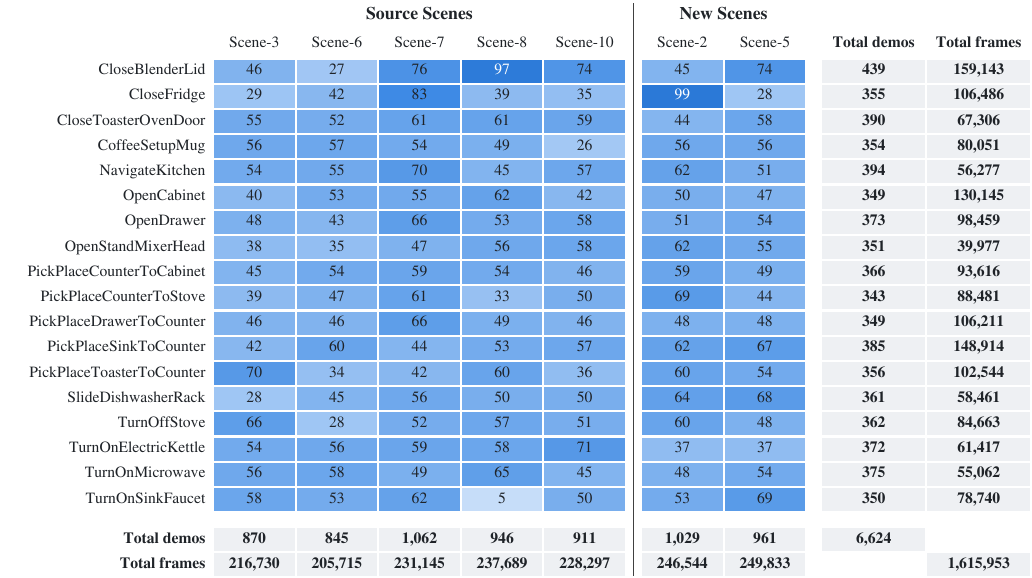}
  \caption{Demonstration statistics. Each cell gives the number of RoboCasa365 demonstrations
    available for a task (row) in a scene (column); darker shading indicates more demonstrations.
    The last two columns give the total number of demonstrations and frames per task over all
    seven scenes, and the last two rows give the corresponding totals per scene.
    The five source scenes provide 4,634 demonstrations (1.12M frames) over 90 scene--task pairs;
    the all-pair regime trains on all of them, and the missing-pair sets withhold all
    demonstrations of the selected pairs. For the two new scenes, we show the full pools, but
    compositional adaptation uses only 20 demonstrations of each of the $K$ demonstrated tasks.}
  \label{fig:data_stats}
\end{figure*}

TuKA~\cite{wang2026tuka} uses Tucker decomposition to represent
shared subspaces and scenario-specific experts for lifelong
vision-and-language navigation. CoSTA studies a different sharing
structure and transfer problem: additive task and scene LoRA
updates for manipulation, with each scene supporting multiple
tasks. We evaluate whether these components can be recombined
for missing source pairs and whether a new scene component
learned from a subset of tasks can support other tasks there.

DART~\cite{dart} addresses the closely related goal of transferring
environmental adaptation across tasks. It derives reusable domain
information from source- and target-domain updates for the same
task, then transfers this information through subspace-aligned
weight arithmetic. CoSTA learns its reusable components during
source training: task LoRAs are trained across scenes, while
scene LoRAs are trained across tasks. During adaptation,
target demonstrations train a new scene LoRA shared across
all tasks, with source demonstrations also included in training.
The new scene LoRA is then composed with each task LoRA,
including those for tasks without target demonstrations.
Thus, the distinction is how transferable scene information is
learned and applied: DART extracts it through weight arithmetic,
whereas CoSTA learns an explicitly shared scene component within
a task--scene LoRA architecture.

\subsection{Scope and Contributions}

Our central question is which organization of adaptation
parameters best supports transfer when task--scene demonstration
coverage is incomplete. We contribute a controlled comparison
of global, task-specific, scene-specific, and task--scene sharing
in pretrained VLAs, matching task identities, scenes, available
demonstrations, and evaluation pairs across methods. The study
distinguishes two transfer requirements: executing missing
combinations of source tasks and scenes without additional
training, and adapting to a scene absent from source training
using demonstrations of only a subset of tasks.

CoSTA provides a simple implementation of task--scene sharing
through two additive LoRA banks trained with the backbone's
imitation-learning objective. Its defining mechanism connects
task specialization across scenes with scene adaptation shared
across tasks. Together, the method and controlled comparisons
examine when this sharing structure benefits undemonstrated
pairs, without requiring an explicit disentanglement objective.

\section{Detailed Experimental Setup}
\label{app:setup}

This section specifies the data partitions, parameter-sharing
strategies, and evaluation protocols used to study multi-task
multi-scene (MTMS) learning. We distinguish \textit{compositional
generalization}, which withholds combinations of known source
tasks and scenes, from \textit{compositional adaptation}, which introduces
a scene absent from source post-training. The all-pair setting
provides a reference with complete source-pair demonstration
coverage.

\begin{figure*}[p]
  \centering
  \includegraphics[width=0.65\textwidth]{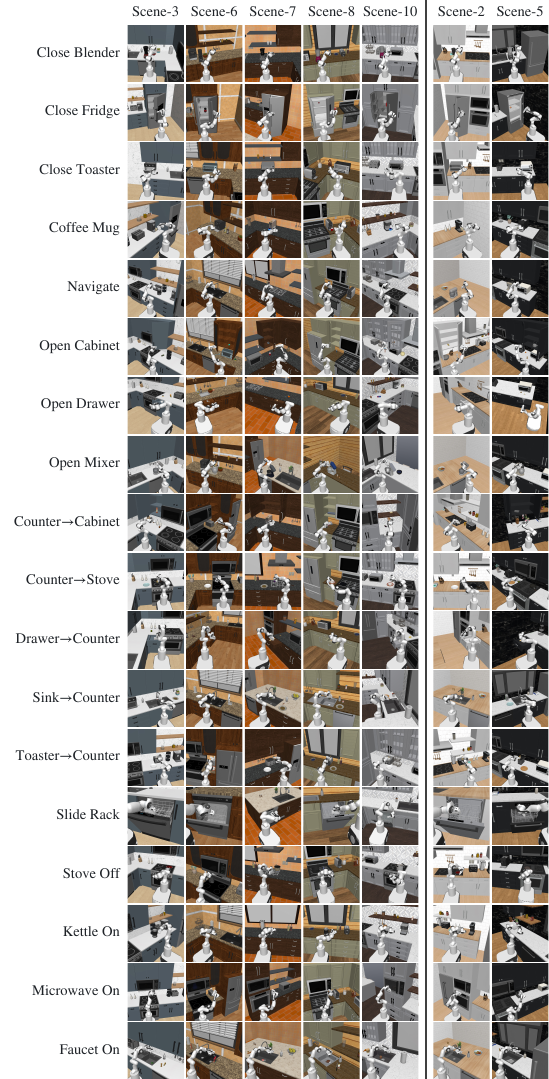}
  \vspace{-3mm}
  \caption{ \small Close Blender (CloseBlenderLid), Close Fridge (CloseFridge),
    Close Toaster (CloseToasterOvenDoor), Coffee Mug (CoffeeSetupMug), Navigate (NavigateKitchen),
    Open Cabinet (OpenCabinet), Open Drawer (OpenDrawer), Open Mixer (OpenStandMixerHead),
    Counter$\rightarrow$Cabinet (PickPlaceCounterToCabinet), Counter$\rightarrow$Stove
    (PickPlaceCounterToStove), Drawer$\rightarrow$Counter (PickPlaceDrawerToCounter),
    Sink$\rightarrow$Counter (PickPlaceSinkToCounter), Toaster$\rightarrow$Counter
    (PickPlaceToasterToCounter), Slide Rack (SlideDishwasherRack), Stove Off (TurnOffStove),
    Kettle On (TurnOnElectricKettle), Microwave On (TurnOnMicrowave), and Faucet On
    (TurnOnSinkFaucet).}
  \label{fig:task_grid}
\end{figure*}

\begin{figure*}[t]
  \centering
  \includegraphics[width=\textwidth]{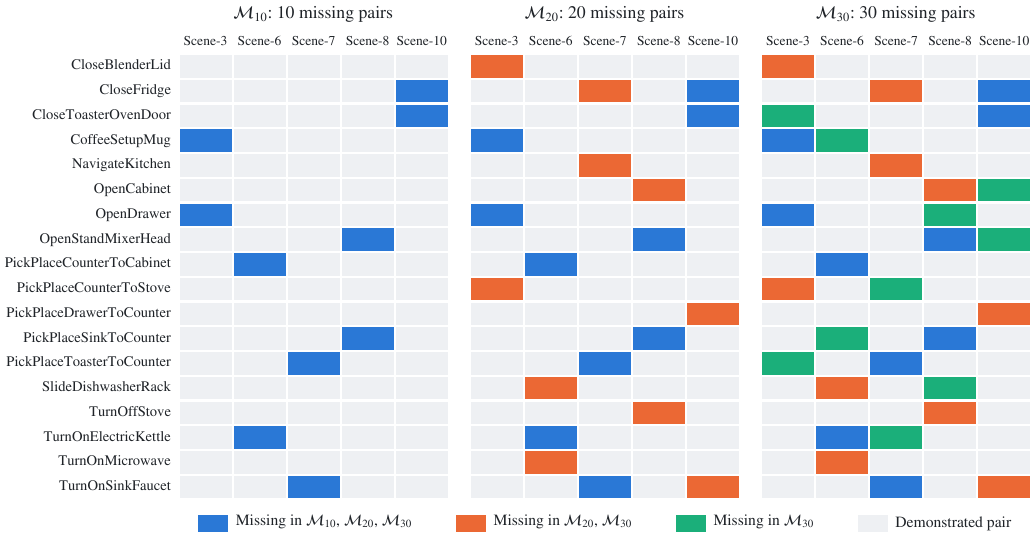}
  \caption{Missing-pair sets for compositional generalization. Each panel shows the
    $18\times5$ grid of tasks (rows) and source scenes (columns). A colored cell is a missing pair:
    all of its demonstrations are withheld from training, so the policy never sees that task in that
    scene. A grey cell is a demonstrated pair. The sets are nested,
    $\Mset_{10}\subsetneq\Mset_{20}\subsetneq\Mset_{30}$, and the color marks the set in
    which a pair is first withheld: blue pairs are missing in all three sets, orange pairs are
    added in $\mathcal{M}_{20}$, and green pairs are added in $\mathcal{M}_{30}$. In $\mathcal{M}_{10}$, the ten missing pairs belong to ten
    different tasks. From $\mathcal{M}_{20}$ on, every task has at least one missing pair but at most
    two, so each task remains demonstrated in at least three source scenes, and each scene keeps
    demonstrations of at least 12 tasks.}
  \label{fig:missing_pair_masks}
\end{figure*}
\subsection{Task and Scene Inventory}
\label{app:inventory}

\paragraph{Dataset and task selection.}
We construct our testbed entirely from the \emph{Target} partition
of RoboCasa365~\cite{robocasa365}, which contains demonstrations
for 50 tasks across ten kitchen scenes. These tasks comprise
18 atomic tasks (\emph{Atomic-Seen}) and 32 composite tasks
(16 \emph{Composite-Seen} and 16 \emph{Composite-Unseen}).
We include all 18 atomic tasks, whose exact identifiers are
listed in \autoref{fig:data_stats}.

We focus on atomic tasks because they remain challenging for current pretrained VLAs while enabling a controlled study of task--scene transfer with shorter execution horizons. Composite tasks introduce the additional
difficulty of executing multiple skills in sequence. Our
generalization and adaptation protocols also apply to composite
tasks: each composite task can serve as a task identity in the
same task--scene grid. Evaluating this extension with stronger
pretrained policies is a natural direction for future work.

\paragraph{Scene definitions and selection.}
Each scene specifies a fixed kitchen layout and style.
The scenes use paired layout/style IDs: scene $i$
corresponds to layout $i$ and style $i$, such as
\texttt{L3\_S3} for scene~3.

We retain seven of the ten provided scenes. In our dataset
inventory, scenes $\{1,4,9\}$ lack demonstrations for at least
one of the selected atomic tasks. We exclude these scenes
so that demonstrations are available for every task--scene
pair before applying our experimental partitions. This
complete coverage supports an all-pair reference and allows
missing demonstrations to be determined by our protocol
rather than by gaps in the underlying dataset.

We use scenes $\{3,6,7,8,10\}$ for source training, comprising
$18 \times 5 = 90$ task--scene pairs, and reserve scenes $\{2,5\}$
for new-scene adaptation. \autoref{fig:scene_overview} illustrates
the elevated and eye-level views of all seven scenes.

\paragraph{Relationship to pretraining.}
All seven scenes belong to RoboCasa365's \emph{Target}
partition, whose kitchens are distinct from those in its
pretraining partition. The selected atomic task identities,
however, are represented in the benchmark's pretraining data.
Our terms \emph{source scene} and \emph{new scene} describe
a further division within the Target partition: source scenes
provide demonstrations for our initial post-training stage,
whereas new-scene demonstrations are introduced into training only during adaptation.

\subsection{Demonstrations and Data Preparation}
\label{app:data}
Let $\mathcal{D}_{t,s}$ denote the set of $n_{t,s}$ unique demonstration
trajectories for task $t$ in scene $s$. Each trajectory contains visual
observations, robot states, task instructions, and expert actions.
Training samples are constructed by extracting action chunks from these
trajectories; thus, the numbers of trajectories, frames, and action
chunks represent distinct quantities.

For source training, we use all available demonstrations from each
permitted task--scene pair and adopt cell-balanced sampling to prevent
pairs with more frames from dominating training. In compositional
generalization, withheld pairs contribute no training demonstrations.
Both compositional generalization and adaptation use the fixed
normalization statistics from the pretrained RoboCasa365 foundation
model checkpoint to ensure a consistent training protocol. For
new-scene adaptation, only demonstrations from selected target tasks
are used, while those from undemonstrated target tasks remain excluded,
even when source-data replay is enabled.

\autoref{fig:task_grid} presents representative observation frames
for all 18 tasks across different scenes.

\subsection{Experimental Scenarios}
\label{app:scenarios}

\paragraph{All-pair source learning.}
Each strategy is trained on the full source set
$\mathcal{F}=\mathcal{T}\times\mathcal{S}$ and evaluated on all 90 pairs.
The resulting policies provide the source parents for adaptation. This is an
optimistic data-availability reference, rather than a mathematical upper
bound on performance.

\paragraph{Compositional generalization.}
We construct three missing-pair sets,
$\Mset_{10}$, $\Mset_{20}$, and $\Mset_{30}$,
by withholding all demonstrations from 10, 20, and 30
task--scene pairs, respectively. These sets are nested:
$\Mset_{10}\subsetneq\Mset_{20}\subsetneq\Mset_{30}$.
Models are trained only on the remaining pairs and evaluated
on both demonstrated and missing pairs.
\autoref{fig:missing_pair_masks} visualizes the three
missing-pair configurations.

\paragraph{Compositional adaptation.}
Each target scene is adapted independently from the
corresponding all-pair source model.
For each target scene, demonstrations are provided for only
$K\in\{2,4,8\}$ of the 18 tasks, while evaluation covers
all 18 tasks, including those without target-scene
demonstrations. Each demonstrated task contributes 20 unique
trajectories, yielding 40, 80, and 160 target-scene
demonstrations for $K=2,4,8$, respectively.

\subsection{Task Selection in the New Scene}
\label{app:selection}
We consider two target scenes, A and B (Scenes 2 and 5 in
\autoref{fig:scene_overview}). For each target scene $s^\star$,
we select a subset of $K$ demonstrated tasks,
$\mathcal{A}_K(s^\star)\subset\mathcal{T}$, using one of
three strategies: Lowest-target, Source--target gap, or Random.

\paragraph{Selection strategies.}
Let $b_{t,s}$ denote the success rate (SR) of the
all-pair Joint-FT model on task $t$ in scene $s$ before
target-scene adaptation, and let
$\bar b_t=|\mathcal{S}|^{-1}\sum_{s\in\mathcal{S}}b_{t,s}$
denote its average SR across the five source scenes.
The three strategies select tasks as follows:
\begin{align}
\mathcal{A}^{\mathrm{low}}_K(s^\star)
&= \operatorname{BottomK}_{t\in\mathcal{T}}
\, b_{t,s^\star},\\
\mathcal{A}^{\mathrm{gap}}_K(s^\star)
&= \operatorname{TopK}_{t\in\mathcal{T}}
\, \bigl[\bar b_t-b_{t,s^\star}\bigr],\\
\mathcal{A}^{\mathrm{rand}}_K
&= \{t^{\mathrm{rand}}_1,\ldots,
t^{\mathrm{rand}}_K\},
\end{align}
where $\operatorname{BottomK}$ and $\operatorname{TopK}$
return the $K$ tasks with the smallest and largest
scores, respectively.

\emph{Lowest-target} prioritizes tasks with the lowest
pre-adaptation SR in the target scene, focusing on tasks
the source model struggles with most.
\emph{Source--target gap} prioritizes tasks exhibiting
the largest performance drop from source scenes to the
target scene, emphasizing scene-specific degradation
rather than absolute task difficulty.
\emph{Random} serves as a performance-agnostic control.
We generate a fixed random ordering of all 18 tasks by
applying \texttt{random.Random(42).shuffle} to the
alphabetically sorted task list and use the same ordering
for both target scenes.

\begin{figure}[t]
  \centering
  \includegraphics[width=\columnwidth]{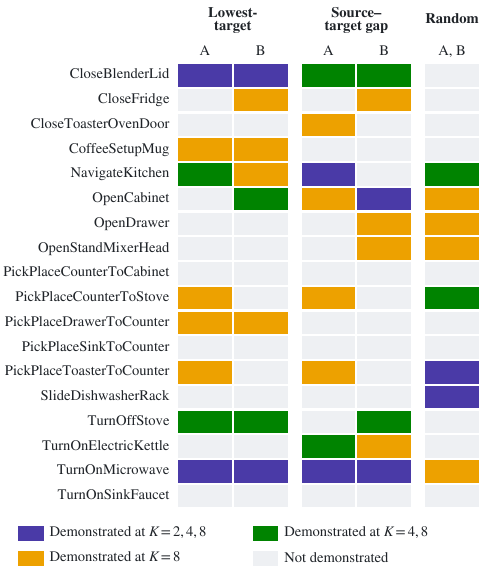}
  \caption{Demonstrated tasks in new scenes A (Scene-2) and B (Scene-5) for each task selector.
    Each column is one selector in one scene, and a colored cell marks a demonstrated task. The
    sets are nested in $K$: purple tasks are demonstrated at $K=2$, 4, and 8, green tasks are added
    at $K=4$, and yellow tasks are added at $K=8$; grey tasks are not demonstrated.
    Lowest-target and Source--target gap select tasks separately in each scene, whereas Random
    uses one ordering shared by both scenes. Each demonstrated task contributes 20 new-scene
    demonstrations.}
  \label{fig:task_selection}
\end{figure}

\paragraph{Demonstration protocol.}
For each strategy and target scene, tasks are ranked once,
and the top $K$ tasks are selected, ensuring nested sets
$\mathcal{A}_2\subsetneq\mathcal{A}_4
\subsetneq\mathcal{A}_8$.
Each selected task contributes 20 target-scene
demonstrations, with the same trajectories reused
across values of $K$ and selection strategies.
Source demonstrations remain available during adaptation,
while target-scene demonstrations from unselected tasks
are strictly excluded. \autoref{fig:task_selection} visualizes
the selections across strategies and target scenes.

\subsection{Training Details}
\label{app:implementation}

\subsubsection{Backbones}

\paragraph{GR00T.}
Our primary backbone is \texttt{GR00T-N1.5-3B}~\cite{groot,groot15},
initialized from RoboCasa365's released pretraining checkpoint
at step 80,000.\footnote{
\href{https://huggingface.co/robocasa/robocasa365_checkpoints/tree/main/gr00t_n1-5/foundation_model_learning/pretraining/checkpoint-80000}
{GR00T RoboCasa365 pretraining checkpoint.}}
This checkpoint is obtained by further training GR00T N1.5
on RoboCasa365's pretraining mixture of human demonstrations
and synthetic MimicGen trajectories. In our experiments, the Eagle vision--language model (VLM)
is frozen for all methods, and adaptation is restricted to
the action head. The action head includes a 16-block diffusion
transformer (DiT), a four-block self-attention module that
processes vision--language tokens, and the associated input
and output projections. It predicts 16-step action chunks
using flow matching, with 4 integration steps at inference.

\paragraph{$\pi_{0.5}$.}
We additionally evaluate $\pi_{0.5}$~\cite{pi05}, initialized
from RoboCasa365's \texttt{pi05\_pretrain\_human300} checkpoint
at step 75,000.\footnote{
\href{https://huggingface.co/robocasa/robocasa365_checkpoints/tree/main/pi05_pretrain_human300/multitask_learning/75000}
{$\pi_{0.5}$ RoboCasa365 pretraining checkpoint.}}
This checkpoint is obtained by further training the released
$\pi_{0.5}$ base model on human demonstrations from
RoboCasa365's 300-task pretraining dataset. $\pi_{0.5}$ combines a PaliGemma vision--language
backbone, consisting of a 27-block SigLIP vision encoder
and an 18-block Gemma language model, with an 18-block
action expert. Conditioned on visual observations,
language instructions, and robot state, the action expert
predicts continuous action chunks using flow matching.

\subsubsection{Fine-Tuning Strategies}

\paragraph{Adaptation scope.}
For GR00T, Joint-FT fully fine-tunes the action head while
keeping the VLM frozen. All LoRA strategies likewise operate
only within the action head, with the underlying pretrained
weights frozen.

For $\pi_{0.5}$, Joint-FT fine-tunes the entire model,
including the vision encoder, language backbone, and action
expert. All LoRA strategies attach adapters to the attention
query, key, value, and output projections and the feed-forward
projections in these three modules, while freezing the
underlying pretrained weights. Thus, Joint-FT denotes full
fine-tuning within the adaptation scope specified for each
backbone: the action head for GR00T and the full model for
$\pi_{0.5}$.

\paragraph{LoRA organization.}
The LoRA-based strategies differ in how adaptation parameters
are organized and shared across task--scene pairs.
Joint-LoRA uses a single LoRA shared across all pairs.
Task-LoRA maintains one LoRA per task, shared across scenes,
whereas Scene-LoRA maintains one LoRA per scene, shared
across tasks. In contrast, \method maintains two
complementary LoRA banks, one for tasks and one for scenes.
For each task--scene pair $(t,s)$, only the corresponding
task and scene LoRAs are activated and composed during
training and inference. During source training, both
adapters are updated using demonstrations from that pair.
During new-scene adaptation, the active adapters are
updated according to the freezing rules of each \method
variant, as detailed in the following sections.

\paragraph{LoRA details.}
For GR00T, we use rank $r=128$ for Task-LoRA,
Scene-LoRA, and each \method LoRA bank, and
$r=256$ for Joint-LoRA. For $\pi_{0.5}$, the
corresponding ranks are $r=64$ and $r=128$.
Within each backbone, all methods apply LoRA to the
same weight matrices, with scaling factor $\alpha=2r$ during training.
We double the rank of Joint-LoRA to match the number
of active adaptation parameters in \method, which
composes two rank-$r$ LoRAs per task--scene pair.
In contrast, Task-LoRA and Scene-LoRA activate only
one rank-$r$ LoRA. This design controls for active
adaptation capacity between Joint-LoRA and \method. For \method, task and scene LoRA updates are combined
with equal weights during training. At inference, we
apply fixed composition coefficients of 1.0 and 0.5
to the task and scene LoRA updates, respectively,
across all experimental settings.

\paragraph{Training objectives and parameter counts.}
Each backbone uses its native imitation-learning objective.
Within a backbone and experimental setting, all methods
start from the same pretrained checkpoint and use the same
demonstration set. \autoref{app:tab:methods} and
\autoref{app:tab:methods-pi05} summarize the adaptation
parameter counts for the source setting with 18 tasks
and five scenes.

\begin{table}[t]
\centering
\small
\setlength{\tabcolsep}{4pt}
\caption{
\textbf{Adaptation parameters for GR00T.}
All methods keep the VLM frozen.
The LoRA bank is specified as the number of adapters
$\times$ rank per adapter; CoSTA has 18 task and five scene
adapters.
Active and total counts are approximate and reported
in millions (M).
}
\label{app:tab:methods}
\begin{tabular}{@{}lcrr@{}}
\toprule
Method & LoRA bank & Active (M) & Total (M) \\
\midrule
Joint-FT   & --                 & 1,070.0 & 1,070.0 \\
Joint-LoRA & $1 \times 256$     &   156.2 &   156.2 \\
Scene-LoRA & $5 \times 128$     &    78.1 &   390.5 \\
Task-LoRA  & $18 \times 128$    &    78.1 & 1,405.8 \\
CoSTA      & $(18+5)\times128$  &   156.2 & 1,796.3 \\
\bottomrule
\end{tabular}
\end{table}

\begin{table}[t]
\centering
\small
\setlength{\tabcolsep}{4pt}
\caption{
\textbf{Adaptation parameters for $\pi_{0.5}$.}
Joint-FT updates the full model.
LoRA adapters span the vision encoder, language backbone,
and action expert.
The LoRA bank is specified as the number of adapters
$\times$ rank per adapter; CoSTA has 18 task and five scene
adapters.
Active and total counts are approximate and reported
in millions (M).
}
\label{app:tab:methods-pi05}
\begin{tabular}{@{}lcrr@{}}
\toprule
Method & LoRA bank & Active (M) & Total (M) \\
\midrule
Joint-FT   & --                & 3,350.0 & 3,350.0 \\
Joint-LoRA & $1 \times 128$    &   381.0 &   381.0 \\
Scene-LoRA & $5 \times 64$     &   190.5 &   952.5 \\
Task-LoRA  & $18 \times 64$    &   190.5 & 3,429.0 \\
CoSTA      & $(18+5)\times64$  &   381.0 & 4,381.5 \\
\bottomrule
\end{tabular}
\end{table}

\paragraph{Pair-balanced sampling.}
All methods adopt the same pair-balanced sampling strategy.
For each training sample, we first uniformly select a
permitted task--scene pair, then uniformly sample a frame
from its demonstration trajectories. This ensures equal
sampling probability across task--scene pairs, regardless
of differences in demonstration counts or trajectory lengths,
enabling a controlled comparison between the baselines
and \method.

\paragraph{\method variants for compositional adaptation.}
We investigate three LoRA-update strategies specifically
for compositional adaptation. Following the joint training
approach of Bridge Data~\cite{bridge}, adaptation combines
the limited target-scene demonstrations $\D_{\Pset_\star}$
with all source demonstrations $\D_{\Fset}$.
All variants initialize from the same all-pair \method
checkpoint and introduce a new scene-specific LoRA.
They share the same source-training procedure and
adaptation data, differing only in which task and scene
LoRAs are updated during adaptation. The pretrained
backbone remains frozen throughout.

\begin{itemize}
    \item \textbf{CoSTA-Joint} updates all task LoRAs,
    all source-scene LoRAs, and the new-scene LoRA.
    Task LoRAs with target demonstrations receive supervision
    from both target data and source replay; task LoRAs
    without target demonstrations are updated only through
    source replay.

    \item \textbf{CoSTA-FixedScene} freezes all source-scene
    LoRAs while updating all task LoRAs and the new-scene
    LoRA. Source replay can therefore continue to update
    task LoRAs, including those without target demonstrations,
    while preserving the learned source-scene LoRAs.

    \item \textbf{CoSTA-FixedTask} freezes the task LoRAs
    for the $18-K$ tasks without target demonstrations.
    It updates the $K$ demonstrated-task LoRAs, all
    source-scene LoRAs, and the new-scene LoRA.
    Although an undemonstrated task's LoRA remains fixed,
    its behavior in the new scene can still change because
    it is composed with the new-scene LoRA learned from
    the demonstrated tasks.
\end{itemize}

\autoref{tab:app-freezing} summarizes these update rules.
In every variant, each demonstration activates only its
corresponding task and scene LoRAs. A LoRA is updated
only when it is both activated and permitted to train
under the selected variant.

\begin{table*}[t]
\centering
\begin{tabular}{@{}lcccc@{}}
\toprule
Variant & Demo task LoRAs & Undemo task LoRAs
& Source-scene LoRAs & New-scene LoRA \\
\midrule
CoSTA-Joint      & Train & Train  & Train  & Train \\
CoSTA-FixedScene & Train & Train  & Freeze & Train \\
CoSTA-FixedTask  & Train & Freeze & Train  & Train \\
\bottomrule
\end{tabular}
\caption{\textbf{LoRA-update strategies for compositional adaptation.}
Demo and Undemo denote tasks with and without demonstrations
in the new scene, respectively; both groups have source demonstrations.
All variants use source replay and train the new-scene LoRA.
``Train'' means eligible for updates when activated by a sample;
``Freeze'' means held fixed throughout adaptation.
The pretrained backbone remains frozen in all variants.}
\label{tab:app-freezing}
\end{table*}

\subsection{Training Configuration}
\label{app:optimization}

\paragraph{Shared settings.}
All runs use AdamW with $\epsilon=10^{-8}$, a cosine
learning-rate schedule with linear warmup, gradient-norm
clipping at 1.0, \texttt{bf16} mixed precision, and training
seed 42. The backbone-specific configurations are described
below.

\paragraph{GR00T.}
Following the official RoboCasa365 training configuration,
we use AdamW with $(\beta_1,\beta_2)=(0.95,0.999)$,
weight decay of $10^{-5}$, and a global batch size of 128.
For source training, Joint-FT uses a peak learning rate of
$3\times10^{-5}$ and is trained for 60k steps.
All LoRA-based methods, including \method, use a peak
learning rate of $1\times10^{-4}$.
Joint-LoRA is trained for 60k steps.
For Task-LoRA and Scene-LoRA, adapters are trained
independently, with 10k steps per task adapter and
20k steps per scene adapter, respectively.
We train \method for 100k steps in the all-pair setting
and 60k steps for each missing-pair configuration.

\paragraph{$\pi_{0.5}$.}
We use AdamW with $(\beta_1,\beta_2)=(0.9,0.95)$,
weight decay $10^{-10}$, and a global batch size of 64.
The learning rate increases linearly during the first
1k steps, then follows a cosine schedule that decays to
10\% of its peak value.
For source training, Joint-FT uses a peak learning rate
of $2.5\times10^{-5}$ and trains for 30k steps.
All LoRA baselines and \method use a peak learning rate
of $5\times10^{-5}$. We train \method for 60k steps in
the all-pair setting and 30k steps in each missing-pair
setting.

\paragraph{New-scene adaptation.}
For compositional adaptation, all evaluated methods
are trained for 3k, 6k, and 12k steps when demonstrations
cover $K=2,4,$ and $8$ tasks, respectively. Thus, the adaptation budget scales
linearly with the number of demonstrated tasks and is
matched across methods at each value of $K$.

\subsection{Evaluation and Aggregation}
\label{app:evaluation}

\begin{table*}[h]
\centering
\begin{tabular}{@{}lrrrl@{}}
\toprule
Setting & Source train pairs & Target train pairs
& Missing pairs & Evaluation \\
\midrule
All-pair & 90 & 0 & 0
& $\operatorname{SR}(\mathcal{F})$ \\
$\mathcal{M}_{10}$ & 80 & 0 & 10
& $\operatorname{SR}(\mathcal{P})$ /
  $\operatorname{SR}(\mathcal{M})$ /
  $\operatorname{SR}(\mathcal{F})$ \\
$\mathcal{M}_{20}$ & 70 & 0 & 20
& $\operatorname{SR}(\mathcal{P})$ /
  $\operatorname{SR}(\mathcal{M})$ /
  $\operatorname{SR}(\mathcal{F})$ \\
$\mathcal{M}_{30}$ & 60 & 0 & 30
& $\operatorname{SR}(\mathcal{P})$ /
  $\operatorname{SR}(\mathcal{M})$ /
  $\operatorname{SR}(\mathcal{F})$ \\
Adaptation, $K=2$ & 90 & 2 & 16 target
& $\operatorname{SR}(\mathcal{P}^{*})$ /
  $\operatorname{SR}(\mathcal{M}^{*})$ /
  $\operatorname{SR}(\mathcal{F}^{*})$ \\
Adaptation, $K=4$ & 90 & 4 & 14 target
& $\operatorname{SR}(\mathcal{P}^{*})$ /
  $\operatorname{SR}(\mathcal{M}^{*})$ /
  $\operatorname{SR}(\mathcal{F}^{*})$ \\
Adaptation, $K=8$ & 90 & 8 & 10 target
& $\operatorname{SR}(\mathcal{P}^{*})$ /
  $\operatorname{SR}(\mathcal{M}^{*})$ /
  $\operatorname{SR}(\mathcal{F}^{*})$ \\
\bottomrule
\end{tabular}
\caption{\textbf{Demonstration coverage and evaluation sets.}
$\mathcal{F}$ denotes all 90 source task--scene pairs,
$\mathcal{P}$ denotes the demonstrated source pairs, and
$\mathcal{M}=\mathcal{F}\setminus\mathcal{P}$ denotes the missing pairs.
The superscript $*$ indicates pairs in a new scene:
$\mathcal{F}^{*}$ contains all 18 tasks paired with that scene,
$\mathcal{P}^{*}$ contains the $K$ demonstrated pairs, and
$\mathcal{M}^{*}=\mathcal{F}^{*}\setminus\mathcal{P}^{*}$
contains the remaining $18-K$ undemonstrated pairs.
Adaptation starts from the corresponding all-pair source model
and includes all source demonstrations.}
\label{tab:app-scenarios}
\end{table*}

\autoref{tab:app-scenarios} summarizes the demonstration
coverage and evaluation sets for each setting.
We evaluate each task--scene pair using 50 rollouts.
For an evaluation set $\mathcal{E}$, we report the
unweighted mean of its pair-level success rates:
\begin{equation}
\operatorname{SR}(\mathcal{E})
=
\frac{1}{|\mathcal{E}|}
\sum_{(t,s)\in\mathcal{E}}
\operatorname{SR}_{t,s}.
\end{equation}

\section{Additional Results}
\label{app:results}

\subsection{Additional Task-Selection Results on GR00T}
\label{app:results-selectors}

We extend the Lowest-target comparison in the main paper
to Source--target gap and Random selection. For a given scene and $K$, all
methods within a table receive demonstrations of the same $K$ tasks. 

\paragraph{Transfer to undemonstrated tasks depends on the selected tasks.}
With Source--target gap selection, all three CoSTA variants exceed Joint-FT
on both Demo and Undemo in both scenes at every $K$
(Table~\ref{tab:source-target-gap}). For example, at $K=4$ in Scene~A,
CoSTA-FixedTask reaches 84.0\% on the 14 undemonstrated tasks, 8.7 percentage
points above Joint-FT (75.3\%). Those 14 task adapters remain frozen during
adaptation. Each is paired at inference with the new-scene adapter trained on
the four demonstrated tasks.

Random selection yields a different pattern in Scene~B
(Table~\ref{tab:random-anchors}). At $K=4$, all three variants reach
80.0--81.5\% on Demo, compared with 71.5\% for Joint-FT, while their Undemo
scores range from 54.0\% to 54.6\%, compared with 55.6\% for Joint-FT.
At $K=8$, all three variants exceed Joint-FT on both groups.
\begin{table}[t]
  \centering
    \caption{\textbf{Source--target gap task selection on GR00T.}
   Success rates (\%) on the $K$ demonstrated and $18-K$ undemonstrated
  tasks in each new scene. }
  \label{tab:source-target-gap}
  \scriptsize
  \setlength{\tabcolsep}{2pt}
  \renewcommand{\arraystretch}{1.15}
  \begin{tabular*}{\columnwidth}{@{\extracolsep{\fill}}ll*{6}{r}@{}}
    \toprule
    \multirow{2}{*}{Scene} & \multirow{2}{*}{Method}
      & \multicolumn{2}{c}{$K=2$}
      & \multicolumn{2}{c}{$K=4$}
      & \multicolumn{2}{c}{$K=8$} \\
    \cmidrule(lr){3-4}\cmidrule(lr){5-6}\cmidrule(lr){7-8}
      & & Demo & Undemo & Demo & Undemo & Demo & Undemo \\
    \midrule
    \multirow{4}{*}{\textbf{A}}
      & Joint-FT         & 55.0 & 71.3 & 54.5 & 75.3 & 66.5 & 75.4 \\
      & Task-LoRA      &    82.0  & 75.1 &   62.5   &  79.0 &   72.5  &  79.2 \\
        \dashcline{2-8}
      & CoSTA-Joint      & 76.0 & 76.9 & 69.5 & 81.7 & 74.0 & 77.6 \\
      & CoSTA-FixedScene & 80.0 & \textbf{77.3} & \textbf{70.0} & 82.9 & \textbf{77.0} & 79.0 \\
      & CoSTA-FixedTask  & \textbf{87.0} & 76.6 & 69.5 & \textbf{84.0} & 76.8 & \textbf{81.2} \\
    \midrule
    \multirow{4}{*}{\textbf{B}}
      & Joint-FT         & 63.0 & 65.8 & 42.5 & 71.1 & 60.5 & 74.4 \\
      & Task-LoRA      &   78.0 &66.4 &    50.0   & \textbf{74.9} & 62.8 & 76.8 \\
      \dashcline{2-8}
      & CoSTA-Joint      & 82.0 & 65.9 & 51.5 & 73.7 & \textbf{64.0} & \textbf{81.6} \\
      & CoSTA-FixedScene & 69.0 & 65.9 & 51.0 & 74.0 & 61.5 & 81.2 \\
      & CoSTA-FixedTask  & \textbf{84.0} & \textbf{66.8} & \textbf{54.0} & {74.1} & \textbf{64.0} & 81.4 \\
    \bottomrule
  \end{tabular*}
\end{table}

\begin{table}[t]
  \centering
  \caption{\textbf{Random anchor selection on GR00T.}
  Success rates (\%) on the $K$ demonstrated and $18-K$ undemonstrated
  tasks in each new scene.}
  \label{tab:random-anchors}

  \scriptsize
  \setlength{\tabcolsep}{2pt}
  \renewcommand{\arraystretch}{1.15}
  \begin{tabular*}{\columnwidth}
    {@{\extracolsep{\fill}}ll*{6}{r}@{}}
    \toprule
    \multirow{2}{*}{Scene} & \multirow{2}{*}{Method}
      & \multicolumn{2}{c}{$K=2$}
      & \multicolumn{2}{c}{$K=4$}
      & \multicolumn{2}{c}{$K=8$} \\
    \cmidrule(lr){3-4}\cmidrule(lr){5-6}\cmidrule(lr){7-8}
      & & Demo & Undemo & Demo & Undemo & Demo & Undemo \\
    \midrule
    \multirow{4}{*}{\textbf{A}}
      & Joint-FT
      & 74.0 & 66.9 & 70.5 & 68.4 & 77.5 & 65.6 \\
      & Task-LoRA      
      &   81.0   &  70.5    &   78.5   &   71.0   &   82.3   & 69.2\\
    \dashcline{2-8}
      & CoSTA-Joint
      & \textbf{88.0} & 69.3 & 79.5 & 70.9 & 83.8 & 69.2 \\
      & CoSTA-FixedScene
      & 80.0 & \textbf{71.8} & \textbf{80.5} & 70.1 & 87.3 & 66.8 \\
      & CoSTA-FixedTask
      & 84.0 & 71.6 & 80.0 & \textbf{71.3}
      & \textbf{89.0} & \textbf{70.0} \\
    \midrule
    \multirow{4}{*}{\textbf{B}}
      & Joint-FT
      & 78.0 & \textbf{57.9} & 71.5 &{55.6} & 80.3 & 60.4 \\
      & Task-LoRA      
      &   83.0   &  57.4    &   77.0   &  \textbf{55.9}    & 83.0    & 62.0\\
    \dashcline{2-8}
      & CoSTA-Joint
      & 83.0 & 56.8 & 81.0 & 54.6 & 83.8 & 63.2 \\
      & CoSTA-FixedScene
      & \textbf{85.0} & 56.5 & \textbf{81.5} & 54.0
      & \textbf{86.5} & \textbf{65.6} \\
      & CoSTA-FixedTask
      & 84.0 & 56.5 & 80.0 & 54.3 & 86.0 & 62.8 \\
    \bottomrule
  \end{tabular*}
\end{table}

\subsection{Results with $\pi_{0.5}$}
\label{app:results-pi05}

We follow the same all-pair and missing-pair protocols as
the GR00T experiments to examine whether the benefits of
composing task and scene adapters generalize to $\pi_{0.5}$.
As shown in \autoref{tab:pi05-source}, the results are
consistent with those observed for GR00T: Task-LoRA remains
the strongest baseline, while \method further improves
performance on both demonstrated and missing pairs.

\begin{table}[t]
\centering
\setlength{\tabcolsep}{2pt}
\renewcommand{\arraystretch}{1.12}

\caption{ \textbf{$\pi_{0.5}$ compositional generalization and
all-pair MTMS learning.}
Success rates on all ($\Fset$), demonstrated ($\Pset$),
and missing ($\Mset$) task--scene pairs across three
missing-pair settings. Parentheses indicate percentage-point
differences relative to Joint-FT. Consistent with the
GR00T results, \method improves performance on both
demonstrated and missing pairs across all settings, with
gains extending to the all-pair setting under complete
demonstration coverage.}

\label{tab:pi05-source}

\begin{tabular*}{\columnwidth}{@{\extracolsep{\fill}}llccccc@{}}
\toprule
Setting & Eval.
& \shortstack{Joint\\FT}
& \shortstack{Joint\\LoRA}
& \shortstack{Scene\\LoRA}
& \shortstack{Task\\LoRA}
& \method \\
\midrule

All-pair & $\Fset$ & 71.5
& \srneg{70.7}{-0.8}
& \srneg{65.8}{-5.7}
& \srpos{75.2}{+3.7}
& \srpos{\textbf{76.4}}{+4.9} \\

\midrule
$\Mset_{10}$ & $\Fset$ & 70.3
& \srpos{71.2}{+0.9}
& \srneg{62.2}{-8.1}
& \srpos{73.5}{+3.2}
& \srpos{\textbf{74.9}}{+4.6} \\

& $\Pset$ & 72.6
& \srpos{73.1}{+0.5}
& \srneg{64.5}{-8.1}
& \srpos{75.7}{+3.1}
& \srpos{\textbf{76.9}}{+4.3} \\

& $\Mset$ & 51.8
& \srpos{55.6}{+3.8}
& \srneg{43.4}{-8.4}
& \srpos{56.0}{+4.2}
& \srpos{\textbf{59.2}}{+7.4} \\

\midrule
$\Mset_{20}$ & $\Fset$ & 68.7
& \srneg{67.4}{-1.3}
& \srneg{59.4}{-9.3}
& \srpos{72.7}{+4.0}
& \srpos{\textbf{73.9}}{+5.2} \\

& $\Pset$ & 70.4
& \srneg{69.2}{-1.2}
& \srneg{62.5}{-7.9}
& \srpos{74.8}{+4.4}
& \srpos{\textbf{75.3}}{+4.9} \\

& $\Mset$ & 62.6
& \srneg{60.9}{-1.7}
& \srneg{48.7}{-13.9}
& \srpos{65.2}{+2.6}
& \srpos{\textbf{68.8}}{+6.2} \\

\midrule
$\Mset_{30}$ & $\Fset$ & 62.8
& \srpos{64.4}{+1.6}
& \srneg{52.8}{-10.0}
& \srpos{66.8}{+4.0}
& \srpos{\textbf{69.1}}{+6.3} \\

& $\Pset$ & 68.9
& \srpos{70.2}{+1.3}
& \srneg{61.3}{-7.6}
& \srpos{72.5}{+3.6}
& \srpos{\textbf{74.6}}{+5.7} \\

& $\Mset$ & 50.6
& \srpos{52.8}{+2.2}
& \srneg{35.8}{-14.8}
& \srpos{55.4}{+4.8}
& \srpos{\textbf{58.2}}{+7.6} \\

\bottomrule
\end{tabular*}
\end{table}

\section{Limitations and Future Work}
\label{app:limitations}
\paragraph{Task selection for compositional adaptation.}
Our study shows that effective adaptation depends not only
on how many tasks are demonstrated but also on which tasks
are selected. A promising direction is to develop principled
task-selection strategies that explicitly account for how
demonstrations of one task can benefit other tasks in the
new scene, connecting compositional transfer with active
data collection.

\paragraph{Beyond atomic manipulation tasks.}
We focus on atomic manipulation tasks to isolate the effects
of scene--task parameter sharing from other challenges in
robot learning. A natural extension is to investigate
compositional transfer for longer-horizon tasks involving
multiple skills, connecting scene--task compositional
transfer with skill composition.

\paragraph{Real-world robot learning.}
Our controlled simulation testbed enables systematic
comparisons of parameter-sharing strategies under matched
demonstration coverage. An exciting direction is to extend
our compositional transfer framework to physical robots
operating across diverse real-world environments, where
collecting demonstrations for every scene--task pair is
particularly costly. 

\paragraph{Beyond scene and task composition.}
Our study focuses on scenes and tasks as two complementary
axes of knowledge sharing. Future work could incorporate
additional factors, such as robot embodiments and
finer-grained environmental attributes, into the
compositional parameter-sharing framework, towards more
general and reusable robot policies.
\end{document}